\documentclass[10pt,letterpaper]{article}
\usepackage{lmodern}
\usepackage[margin=1in]{geometry}
\usepackage[numbers,sort&compress]{natbib}
\usepackage{amssymb}
\usepackage{amsmath}
\usepackage{graphicx, wrapfig, subcaption, setspace, booktabs}
\usepackage{mathtools}

\usepackage{comment}
\usepackage{amssymb}
\usepackage{amsthm}
\usepackage{booktabs}
\usepackage{multirow}
\usepackage{siunitx}
\usepackage[table]{xcolor}
\usepackage[linesnumbered,ruled,vlined]{algorithm2e}
\usepackage{hyperref}
\hypersetup{hidelinks}
\usepackage{balance}
\usepackage{xspace}

\usepackage{xcolor}
\definecolor{purple}{RGB}{145,70,160}
\definecolor{orange}{RGB}{190,100,20}
\definecolor{magenta}{RGB}{175,55,120}

\usepackage{array}

\newcolumntype{C}[1]{>{\centering\arraybackslash}p{#1}}

\newcommand{\citeseer}{\textsc{CiteSeer}\xspace}
\newcommand{\cora}{\textsc{Cora}\xspace}
\newcommand{\dblp}{\textsc{DBLP}\xspace}
\newcommand{\pubmed}{{\textsc{PubMed}}\xspace}
\newcommand{\comp}{\textsc{Am. Comp.}\xspace}
\newcommand{\photo}{\textsc{Am. Photo}\xspace}

\newcommand{\rank}{\textsc{Rank}\xspace}

\begin{document}
\begin{center}
{\LARGE\bfseries Geometry-Aware Dual-Stage Self-Supervised Learning with a Unified Objective and Cross-Level Filtering\par}
\vspace{1em}
{\large Mohamed Mahmoud Amar$^{1,*\dagger}$, Nairouz Mrabah$^{2,\dagger}$,\\[3pt]
Mohamed Bouguessa$^1$, Abdoulaye Banire Diallo$^1$\par}
\medskip
{\small
$^1$Department of Computer Science, University of Quebec at Montreal, Montreal, Quebec, Canada\\
$^2$Department of Systems Engineering, ETS Montreal, Montreal, Quebec, Canada\\[4pt]
$^*$Corresponding author. Email: \texttt{amar.mohamed\_mahmoud@courrier.uqam.ca}\\
$^\dagger$The first two authors contributed equally to this work.\par}
\end{center}
\begin{abstract}
Graph self-supervised learning (GSSL) has become a key strategy for exploiting graph structure and semantics without relying on costly annotations. Current approaches can be classified into four levels of granularity: node, proximity, cluster, and graph. However, GSSL methods vary in objectives and augmentations across levels, tasks, and datasets, obscuring cross-level interactions. We introduce a unified contrastive objective, dubbed UniGSSL, instantiated at the four levels with a fixed augmentation pipeline across tasks, datasets, and levels. The unified contrastive loss enables a controlled study of dual-stage training where pretraining and finetuning occur at different levels. {Our geometric study identifies abrupt changes in latent representations during naïve level switching, reflected by the gap between linear and intrinsic dimensions (LID--ID).} To mitigate this, we introduce a filter that uses low-dimensional spectral confidence to gradually partition nodes between source- and target-level losses. Across six benchmarks, the single-stage model ({\textsc{SS-UniGSSL}}) matches or surpasses state-of-the-art level-specific baselines, while the dual-stage model ({\textsc{DS-UniGSSL}}) further improves downstream performance. Finally, \textsc{DSF-UniGSSL}, the filtered dual-stage model, {achieves strong overall performance and generally smoother LID--ID transitions, supporting the effectiveness of the pretraining-filtering-finetuning paradigm.} The implementation is available for reproducibility at {\href{https://github.com/MMAMAR/DSF-UniGSSL}{\textcolor{blue}{https://github.com/MMAMAR/DSF-UniGSSL}}}{.}

\end{abstract}

\section{Introduction}
Graph self-supervised learning (GSSL) {\cite{xie2022self}} has emerged as a key technique in learning relevant representations from graph-structured data without the need for expensive and time-consuming labels. GSSL aims to identify high-level similarities within the graph and generally employs a pairwise learning framework to solve a pretext task. The pairwise framework operates by using an encoder to bring representations of similar entities of the same level of granularity (e.g., nodes, neighborhoods, clusters, graphs) closer together in the latent space. Central to this approach is Graph Contrastive Learning (GCL) \cite{paper11}, which extends the pairwise framework by also ensuring that dissimilar entities are distanced from one another. GCL involves performing graph augmentation techniques \cite{bu2024improving} to generate similar and corrupted views of graph data. The ultimate goal of GCL is to optimize latent representations for downstream tasks such as node classification~\cite{lin2023exploratory}, and link prediction \cite{zhang2023line}. 

Graph self-supervised learning encompasses various abstraction levels, each with distinct approaches and inherent challenges. Node-level methods ~\cite{paper12,paper13} rely on graph augmentation to pull latent codes of the same node across views closer, but still exhibit limited semantic invariance~\cite{paper15}, dataset dependence~\cite{paper11}, and sensitivity to augmentation hyperparameters~\cite{paper11}. Furthermore, the node-level approaches neglect the higher-level structures in favor of the local information. Proximity-level methods like random walk~\cite{paper21} and adjacency reconstruction~\cite{paper22} focus on neighbor nodes but tend to overemphasize proximity information, which can overshadow the global graph properties. Cluster-level learning~\cite{paper23} applies pseudo-supervision to acquire clustering pseudo-labels, which can cause Feature Randomness~\cite{paper16}. Graph-level learning \cite{paper18,paper19} uses a readout function to create a global graph summary, enhancing node embeddings with overall graph properties but missing out on the detailed structure. 

Although GSSL methods span node-, proximity-, cluster-, and graph-level objectives, each line of work typically develops its specific loss function and data augmentation strategy. This fragmentation makes it difficult to assess how levels interact or to reuse methods across levels. When objective functions and augmentations vary across abstraction levels, with objective designs such as InfoNCE~\cite{paper25} and mutual-information maximization in DGI~\cite{paper18}, it becomes difficult to disentangle the effect of the abstraction level from that of the training design. We address this fragmentation by introducing a unified contrastive loss and one augmentation strategy uniformly across node, proximity, cluster, and graph levels. By instantiating the same objective at different abstraction levels, we create a common ground for comparing level-specific performance and for composing levels within a single pipeline. This unified perspective isolates the effect of the abstraction level from variations in training objectives and data augmentations. The proposed unified formulation achieves competitive results compared with the performance of state-of-the-art methods for each level of abstraction, while using the same augmentation hyperparameters and loss function framework.

From another perspective, conventional GSSL often relies on a single pretext task, which {cannot} fully exploit the rich structure of graphs. This conviction leads to the emergence of multi-level GSSL \cite{paper30}. In particular, dual-level GSSL consists of training a Graph Neural Network (GNN) on two pretext tasks targeting different graph abstraction levels before solving the downstream task. Within this framework, there are two principal paradigms for training dual-level GSSL models: independent training (i.e., pretraining and finetuning) and joint training. The dual-task GSSL methods, such as ParetoGNN \cite{paper1} and AutoSSL \cite{paper2}, only consider the joint training paradigm to reconcile different pretext tasks. In this work, we adopt the independent training paradigm (i.e., dual-stage GSSL), and we focus on the synergy between pretraining and finetuning. Notably, we exploit the flexibility offered by the unified formulation to extend it to the dual-stage paradigm. More precisely, we examine the transition regime between two abstraction levels in self-supervised training from a geometric perspective. 

A key geometric perspective for understanding the independent training paradigm for dual-stage GSSL is to assess the Intrinsic Dimension (ID) and Linear Intrinsic Dimension (LID) of the latent manifolds. On the one hand, ID \cite{paper4} describes the least number of parameters required to represent the data without losing information. On the other hand, LID \cite{paper3} refers to the dimensionality of the smallest linear subspace that can enclose the data manifold within a certain tolerance. The difference between LID and ID provides a practical diagnostic of the relation between intrinsic structure and its linear approximation. A large LID--ID gap is consistent with a manifold that requires more linear dimensions than intrinsic coordinates for its representation. Tracking this discrepancy therefore helps identify changes in latent geometry during cross-level training.

Our geometric analysis of dual-stage GSSL reveals a sharp transformation of the latent manifolds when shifting from pretraining to finetuning. The discrepancy between the LID and ID does not change smoothly. {Instead, we observe pronounced changes in this diagnostic, consistent with twisting or flattening of the latent structures. These changes are concentrated around the stage transition.} This abrupt transition indicates a substantial reconfiguration of internal representations, which may affect finetuning stability and performance. These findings point to the need for new strategies in the pretraining-finetuning pipeline that can mitigate these distortions and promote a smoother transition between different levels of abstraction.

To address the identified challenges in the transition regime between different levels of abstraction in dual-stage GSSL, we introduce a filtering mechanism. %
The proposed approach is tailored to facilitate a gradual rather than abrupt shift in the training's level of granularity. More specifically, we incrementally transition the focus from the pretraining task to the finetuning task {to promote a gradual transition} between lower and higher scales of abstraction. The filter partitions nodes into high-confidence nodes assigned to the higher-level task and remaining nodes retained for the lower-level task. {During training, the high-confidence set is recomputed from the evolving representations, allowing the allocation of source- and target-level supervision to adapt to the current geometry.} 
{Compared with direct pretraining-finetuning, the proposed paradigm improves overall downstream performance and generally reduces the measured transition fluctuations in the evaluated settings.} 

{\textbf{Contributions.} This work is a foundational study of dual-stage GSSL. It provides insights for better handling the challenges of training GNNs across different levels of abstraction. The main contributions are:}

\begin{itemize}
    \item {\textbf{Unified cross-level contrastive objective (\textsc{SS-UniGSSL}).} 
    We propose a single contrastive training framework that operates across four graph granularities: node, proximity, cluster, and graph. The framework uses the same augmentation protocol across levels, datasets, and tasks. This enables controlled cross-level comparisons while maintaining strong single-stage performance.}

    \item {\textbf{Systematic dual-stage GSSL study and geometric analysis (\textsc{DS-UniGSSL}).} 
    We introduce a dual-stage training protocol that pretrains at one graph granularity and finetunes at another. {Cross-level training provides downstream gains over single-stage strategies, while intrinsic-dimension analyses identify abrupt representation changes during the transition between stages.}}

    \item {\textbf{Geometry-aware filtering for smoother stage transitions (\textsc{DSF-UniGSSL}).} 
    We propose a filtering mechanism that progressively transfers nodes from the pretraining objective to the finetuning objective using confidence estimates computed in a low-dimensional spectral space. {The filter generally smooths the measured transition trajectories and yields the best overall performance in the reported comparisons with single-stage, vanilla dual-stage, and prior multi-task GSSL baselines.}}
\end{itemize}

\section{A Unified Perspective}
\label{sec1}
This section reviews recent advances in single-stage GSSL across graph abstraction levels. We then introduce our unified framework and compare it with the state-of-the-art methods for each level, showcasing its effectiveness and simplicity. 

\subsection{Single-Stage GSSL Methods}

\label{rw_1}
\paragraph{Node-Level} Key methods in contrastive GSSL at the node level include GraphCL \cite{paper11} and GRACE \cite{paper13}. Both methods construct two augmented graph views using edge perturbation and feature masking. Then, the noise-contrastive estimator, commonly known as InfoNCE \cite{paper25}, is employed to maximize a lower bound of the mutual information between the two views. GCA \cite{paper14} enhances GRACE by introducing an adaptive augmentation scheme of the input graph as opposed to random perturbations. The adaptive augmentation scheme is designed to preserve the most important edges and features. Similar to the previous approaches, BGRL \cite{paper12} learns the latent codes by encoding two augmented versions of the graph. Unlike GRACE and GCA, BGRL does not require negative samples to avoid degenerate solutions. Instead, it leverages two graph encoders (online and target encoders). The online encoder predicts target-encoder representations, while the target encoder follows an exponential moving average of the online encoder. As opposed to prior approaches, GCMAE \cite{wang2024generative} combines both generative and contrastive paradigms for graph self-supervised learning in order to achieve superior generalization across multiple graph learning tasks. {More recently, LOHA~\cite{zou2025loha} contrasts low- and high-pass spectral views and fuses them through a spectral-signal-trend feature without graph augmentations.} {CL-GCL~\cite{liang2026clgcl} incorporates community structure through graph coarsening and models local geometry using manifold learning.}

\paragraph{Proximity-Level} Graph augmentation techniques offer limited semantic invariance compared with image augmentation \cite{paper15}. In contrast to node-level GSSL methods, %
proximity-level approaches surpass the need for data augmentation. Instead, these strategies rely on the relationships within a neighborhood to capture semantic invariance. One commonly used technique is Random Walk, which samples a sequence of nodes taken along the edges of a graph randomly. For instance, DeepWalk~\cite{paper21} learns proximity-level representations from truncated random walks using a skip-gram algorithm. Rather than relying on handcrafted augmentations, NCLA \cite{shen2023neighbor} utilizes multi-head Graph Attention Networks (GATs) to automatically learn augmented graph views with adaptive topology. {Recent multi-topology GCL methods, such as MCGRL \cite{xie2026multi}, {further generate multiple graph topologies and contrast} multi-granularity node representations to exploit complementary structural information}. Another common approach is generative GSSL, which reconstructs the graph adjacency matrix using graph autoencoders or models graph distributions using autoregressive models. In MaskGAE \cite{paper27}, a significant percentage of edges are randomly masked, with the goal of reconstructing these edges during training. {GraphPAE~\cite{liu2025graph} extends graph autoencoding with dual feature-position reconstruction, using Laplacian positional encodings and relative distances.}  %

\paragraph{Cluster-Level} Node- and proximity-based GSSL methods overlook the similarities within clusters. To address this problem, some GSSL methods perform joint embedding clustering and feature learning. In essence, an embedding clustering loss is optimized to construct clustering-oriented latent features. Consequently, the latent configuration evolves to minimize within-cluster variance and maximize between-cluster variance \cite{luo2023dual}. In addition to joint clustering and feature learning, DAEGC \cite{paper28} incorporates an attention mechanism to learn more expressive latent representations. Within variational graph auto-encoders, BELBO-VGAE~\cite{paper17} introduces a tighter lower bound on graph likelihood than prior models. This bound embeds a clustering loss, producing clustering-oriented embeddings without a non-Gaussian prior. DGCLUSTER \cite{bhowmick2024dgcluster} is a cluster-level GSSL method with a GNN framework for modularity maximization. It can incorporate auxiliary information such as pairwise memberships and heuristic partitions. {DCGL~\cite{chen2024deep} uses a pseudo-siamese encoder with feature- and cluster-level contrastive signals to learn local/global graphs via shared discriminative centroids.}

\paragraph{Graph-Level} Key methods in contrastive self-supervised learning at the graph level include DGI \cite{paper18} and MVGRL \cite{paper19}. By considering the whole graph, graph-level learning captures global characteristics useful for tasks like graph classification. For instance, DGI uses adversarial noise-contrastive training to maximize mutual information between local representations and a global high-level graph summary. MVGRL extends DGI by contrasting local (i.e., node-level) and global (i.e., graph-level) representations across views generated through graph diffusion and subgraph sampling. In a similar approach, LS-GCL \cite{yang2024local} leverages semantic subgraphs to capture richer local structures and employs a multi-level contrastive loss to jointly align local and global representations. {DGPM~\cite{yan2024empowering} uses dual-level pretraining with node-feature reconstruction, automatic motif discovery, and node-motif matching.}

\subsection{Proposed Formulation}
\label{Proposed_Formulation}
Let $\mathcal{G} = (\mathcal{V}, \mathcal{E}, X)$ be an undirected attributed graph, where $\mathcal{V} = \{v_1, \ldots, v_N\}$ is the set of graph nodes with $N$ being the number of nodes, $\mathcal{E} \subseteq \mathcal{V} \times \mathcal{V}$ is the set of graph edges, and $X \in \mathbb{R}^{N \times J}$ is the feature matrix, {where $\mathbf{x}_i \in \mathbb{R}^{J}$ represents} the feature vector associated with the $i^{th}$ node. We denote by $A = (a_{ij}) \in \mathbb{R}^{N \times N}$ the adjacency matrix that describes the topological structure of the graph, where $a_{ij} = 1$ if there is an edge between nodes $v_i$ and $v_j$ (i.e., $(v_i, v_j) \in \mathcal{E}$), and $a_{ij} = 0$ otherwise. We propose a unified formulation for multiple graph granularity levels, built on the noise-contrastive estimator InfoNCE~\cite{paper25}. Our goal is to learn a GNN encoding function, denoted as $\text{GNN}(X, A) \in \mathbb{R}^{N \times J'}$, which takes the features $X$ and the adjacency matrix $A$ as input and generates node representations within a significantly reduced-dimensional space (i.e., $J' \ll J$). The node embeddings are described by the matrix $H = \text{GNN}(X, A)$, where each vector $h_i \in \mathbb{R}^{J'}$ represents the embedding for node $v_i$. These embeddings are supplied as input for solving various downstream tasks.

We generate three views through stochastic augmentation applied to the initial graph $\mathcal{G}$, denoted as $\widehat{\mathcal{G}}_1 = (\widehat{\mathcal{V}}_1, \widehat{\mathcal{E}}_1, \widehat{X}_1)$, $\widehat{\mathcal{G}}_2 = (\widehat{\mathcal{V}}_2, \widehat{\mathcal{E}}_2, \widehat{X}_2)$, and $\widehat{\mathcal{G}}_3 = (\widehat{\mathcal{V}}_3, \widehat{\mathcal{E}}_3, \widehat{X}_3)$, at each iteration. We define two graph augmentation functions $f^+$ and $f^-$ representing the positive and negative perturbations, respectively. While positive augmentation preserves the essential properties of the graph, the negative one involves changes that significantly alter the graph's structure or features. For positive augmentation, we adopt stochastic edge dropping and node feature masking. For negative augmentation, we employ {random node-feature shuffling}. Then, the GNN encoding function is applied to generate the latent space representation for each view. The first positive view's embeddings are in matrix $U = \text{GNN}(f^+(X, A))$, with $u_i$ representing the embedding vector of node $v_i$ in the first view. The second positive view's embeddings are in matrix $W^+ = \text{GNN}(f^+(X, A))$, with a representation vector $w^+_i$ for node $v_i$. The negative view is represented by the matrix $W^- = \text{GNN}(f^-(X, A))$, with an embedding vector $w^-_i$. The two positive augmentations are independent draws generated through a combination of stochastically random edge dropping and feature dropping, while the negative augmentation is generated by random shuffling of the node features. The dropping scheme is uniform over edges and features (i.e., no degree‑ or feature‑aware weighting). The same drop rates are used across all abstraction levels, downstream tasks, and datasets. This policy keeps augmentation fixed across levels so that performance differences can be attributed to the abstraction level rather than to augmentation mismatches.

We define $m$ as the parameter that indicates the graph granularity level of the self-supervision task. The parameter $m$ should be selected from the set \{ node, proximity, cluster, graph \}. The unified GSSL framework mainly depends on three functions $\mathcal{H}_m$, $\theta$, and $g$. The function $\mathcal{H}_m$ constructs positive samples for each node at different abstraction levels. In particular, it takes a node embedding $u_i$ as input and yields a set of embeddings at the same granularity level within the graph, as detailed in Eq. (\ref{Eq:H_m}). {At the node level, $\mathcal{H}_m(u_i)=\{u_i\}$, so average pooling returns $u_i$.} For proximity-level tasks, possible candidates of the ${\text{Proximity}(\cdot)}$ function include k-hop neighborhood nodes and context anchor nodes \cite{paper30}. We use a proximity function that returns context-anchor representations, since graph convolutions already capture neighbor-level similarities. For the cluster level, the ${\text{Cluster}(\cdot)}$ function depends on the clustering approach. We adopt k-means to select within-cluster representations for each node. Finally, at the graph level, $\mathcal{H}_m$ amounts to the function ${\text{Graph}(\cdot)}$ that returns all node representations.

\begin{equation}
\mathcal{H}_m(u_i)=
\left\{
\begin{array}{ll@{\quad;\quad}ll}
{\{u_i\}} & \text{if } m=\text{node} &
\text{Proximity}(u_i) & \text{if } m=\text{proximity}\\
\text{Cluster}(u_i) & \text{if } m=\text{cluster} &
\text{Graph}(u_i) & \text{if } m=\text{graph}
\end{array}
\right.
\label{Eq:H_m}
\end{equation}

We define a pooling function $g$ that constructs a summary code of an abstraction level from a set of node embeddings. We adopt the average pooling in our experimental protocol, as described by Eq. (\ref{Eq:pooling}). {Let $\mathcal{S}_u$ denote the set of summary codes for view $U$, as defined in Eq.~\eqref{Eq:S}.} The critic $\theta$ measures the similarity between two representations according to a trainable or fixed similarity function ${\operatorname{sim}(\cdot,\cdot)}$. We leverage a non-linear projection function $k$ to enhance the representation capacity of the critic \cite{paper34}. The formula of the critic is provided in Eq. (\ref{Eq:critic}). In particular, our implementation employs cosine similarity for ${\operatorname{sim}(\cdot,\cdot)}$ and a two-layer fully-connected neural network for ${k(\cdot)}$.

\begin{equation}
g(\mathcal{H}_m(u_i)) = \frac{1}{\left | \mathcal{H}_m(u_i) \right |} \sum_{u_j \in \mathcal{H}_m(u_i)} u_j,
\label{Eq:pooling}
\end{equation}

\begin{equation}
\mathcal{S}_u = \left \{g(\mathcal{H}_m(u_1)), \ldots, g(\mathcal{H}_m(u_N))  \right \}, 
\label{Eq:S}
\end{equation}

\begin{equation}
\theta(x, y) = {\operatorname{sim}(k(x), k(y))}.
\label{Eq:critic}
\end{equation}

{
For a fixed abstraction level \(m\), Eq.~\eqref{Eq:M} groups the
contrastive scores by view and abstraction entity. The first index
indicates whether the anchor and summary come from the same view.
The second indicates whether the summary corresponds to the anchor's
entity. The superscripts \(+\) and \(-\) identify the views \(W^+\)
and \(W^-\), respectively. The two positive scores match the anchor
to its own entity in \(U\) and \(W^+\). Summaries of other entities
in either view and all summaries from the corrupted view \(W^-\)
contribute negative scores. The temperature \(\tau\) controls the
sharpness of these scores.
}

\begin{equation}
\begin{aligned}
   & \mathcal{M}_{\mathrm{intra},\mathrm{intra}} = \exp\big(\theta(u_i, g(\mathcal{H}_m(u_i))) / \tau \big), 
   & \mathcal{M}^{+}_{\mathrm{inter},\mathrm{intra}} = \exp\big(\theta(u_i, g(\mathcal{H}_m(w_i^{+}))) / \tau \big), \\
   & \mathcal{M}^{-}_{\mathrm{inter},\mathrm{intra}} = \exp\big(\theta(u_i, g(\mathcal{H}_m(w_i^{-}))) / \tau \big), 
   & \mathcal{M}_{\mathrm{intra},\mathrm{inter}} = \: \: \sum_{\mathclap{s_j \in \mathcal{S}_{u}\setminus \left \{ g(\mathcal{H}_m(u_i)) \right \}}} \exp\big(\theta(u_i, s_j) / \tau \big),\\
   & \mathcal{M}^{+}_{\mathrm{inter},\mathrm{inter}} = \: \: \sum_{\mathclap{s_j \in \mathcal{S}_{w^{+}}\setminus \left \{ g(\mathcal{H}_m(w_i^{+})) \right \}}} \exp\big(\theta(u_i, s_j)  / \tau \big),
   & \mathcal{M}^{-}_{\mathrm{inter},\mathrm{inter}} = \: \: \sum_{\mathclap{s_j \in \mathcal{S}_{w^{-}}\setminus \left \{ g(\mathcal{H}_m(w_i^{-})) \right \}}} \exp\big(\theta(u_i, s_j)  / \tau \big).
\end{aligned}
\label{Eq:M}
\end{equation}

Based on the six $\mathcal{M}$ terms, we can compute the noise-contrastive quantity $\ell(u_i, W^+, W^-)$, as described by Eq. (\ref{Eq:l}). We omit the positive and negative latent representations $W^+$ and $W^-$ from the input signals of the function $\ell$ to simplify the notation. The adaptability of the functions $\mathcal{H}_m$, $f^+$, $f^-$, $\theta$, and $g$ to different roles allows the proposed framework to address various self-supervision tasks at different abstraction levels. As we have two positive views $\widehat{\mathcal{G}}_1$ and $\widehat{\mathcal{G}}_2$ that play symmetric roles, we update the model's parameters $\Theta$ by maximizing the objective function $\mathcal{L}_m$ described in Eq. (\ref{Eq:loss}). The learning process is summarized in {Alg. 1} {in Appendix A of the \href{https://www.dropbox.com/scl/fi/wam9mrvkxoxzd4oc076w7/DSF-UniGSSL_supplementary_material.pdf?rlkey=o7jvclxrfe9sb894nxvka12q5&st=mpry7q43&dl=0}{\textcolor{blue}{Supplementary Material (SM)}}}.

\begin{equation}
\ell(u_i) = \log
\frac{
  \mathcal{M}_{\mathrm{intra},\mathrm{intra}}
  + \mathcal{M}^{+}_{\mathrm{inter},\mathrm{intra}}
}{
  \displaystyle\sum_{b\in\{\mathrm{intra},\mathrm{inter}\}}
  \left[
    \mathcal{M}_{\mathrm{intra},b}
    + \mathcal{M}^{+}_{\mathrm{inter},b}
    + \mathcal{M}^{-}_{\mathrm{inter},b}
  \right]
}.
\label{Eq:l}
\end{equation}

\begin{equation}
\mathcal{L}_m =
\frac{1}{2N}\sum_{i=1}^{N}
\left[
  \ell(u_i,W^+,W^-)
  + \ell(w_i^+,U,W^-)
\right].
\label{Eq:loss}
\end{equation}

{
Although both the node-level and proximity-level objectives use the same message-passing GNN encoder, they define different self-supervised targets. Message passing only determines how each node representation is computed by aggregating information from its neighbors. {At the node level, the within-view positive compares the projected node embedding with itself. For a nonzero projection, its cosine similarity is one, so its score is \(e^{1/\tau}\). This constant enters both the numerator and denominator of Eq.~\eqref{Eq:l}. The cross-view positive measures alignment between the two augmented representations of the same node.} In contrast, the proximity-level objective changes the contrastive entity. The anchor node is matched with a context summary constructed from nodes sampled around it, such as random-walk neighbors, while negatives are other context summaries or corrupted-view summaries. Thus, the proximity-level loss does not duplicate node-level supervision under a GNN encoder. It imposes a context-consistency constraint, whereas the node-level loss enforces same-node cross-view invariance.
}

\subsection{Experimental Settings}

To validate our first contribution, we evaluate the unified contrastive loss and fixed augmentation pipeline across datasets, tasks, and abstraction levels. The experimental protocol aims to show that the proposed Single-Stage Unified GSSL framework, denoted as (\textsc{SS-UniGSSL}) and described in {Alg. 1} ({{SM Appendix A}}) can match or outperform the state-of-the-art approaches of each abstraction level across downstream tasks, while still using the same augmentation hyperparameters and loss function framework. {Our experiments are conducted} on six real-world benchmark datasets: \cora \cite{mccallum2000automating}, \citeseer \cite{giles1998citeseer}, \pubmed \cite{sen2008collective}, \dblp \cite{tang2008arnetminer}, {\textsc{Amazon-Computers}}\xspace \cite{shchur2018pitfalls}, and \textsc{Amazon-Photo}\xspace \cite{shchur2018pitfalls}. We assess performance across three downstream tasks: node classification, node clustering, and link prediction. Due to space constraints, refer to {{SM Appendix B}} for a detailed description of the datasets, downstream tasks, and evaluation metrics. \textsc{SS-UniGSSL} is compared against seventeen state-of-the-art single-stage GSSL methods spanning all graph abstraction levels. Detailed descriptions of these baselines are provided in {{SM Appendix C}}. The hyperparameter settings are presented in {{SM Appendix D}}. 

\subsection{Results}

\begin{table}[htp]
\centering
\fontsize{8}{9.6}\selectfont
\setlength{\tabcolsep}{1pt}
\renewcommand{\arraystretch}{0.95}
\caption{Performance on node classification (Accuracy). AL denotes the Abstraction Level.}
\label{table_node_classification}
\begin{tabular}{l|l|c|c|c|c|c|c|c}
\toprule
AL & Method & \cora & \citeseer & \pubmed & \dblp & \photo & \comp & \rank \\
\midrule
\multicolumn{9}{c}{\textsc{Node Classification} (Accuracy)} \\
\hline

\multirow{5}{*}{\rotatebox{90}{\textsc{Node}}}
& \textsc{GRACE}
& $\underline{83.88 \pm \scriptstyle 0.63}$
& $68.13 \pm \scriptstyle 0.90$
& $85.14 \pm \scriptstyle 0.24$
& $\underline{84.33 \pm \scriptstyle 0.02}$
& $\underline{92.29 \pm \scriptstyle 0.17}$
& $86.20 \pm \scriptstyle 0.46$
& $\underline{2.5}$ \\

& \textsc{BGRL}
& $82.67 \pm \scriptstyle 0.16$
& $66.92 \pm \scriptstyle 0.58$
& $\underline{85.35 \pm \scriptstyle 0.20}$
& $78.43 \pm \scriptstyle 0.33$
& $92.22 \pm \scriptstyle 0.31$
& $\underline{87.69 \pm \scriptstyle 0.13}$
& $3.2$ \\

& \textsc{GCMAE}
& $79.92 \pm \scriptstyle 0.44$
& $\underline{69.29 \pm \scriptstyle 0.20}$
& $84.08 \pm \scriptstyle 0.12$
& $84.25 \pm \scriptstyle 0.07$
& $90.11 \pm \scriptstyle 0.49$
& $86.14 \pm \scriptstyle 0.29$
& $3.8$ \\

& \textsc{LOHA}
& $82.50 \pm \scriptstyle 0.56$
& $66.87 \pm \scriptstyle 0.30$
& $83.43 \pm \scriptstyle 0.61$
& $81.55 \pm \scriptstyle 0.22$
& $90.55 \pm \scriptstyle 0.18$
& $85.34 \pm \scriptstyle 0.43$
& $4.5$ \\

& \textsc{SS-UniGSSL}
& $\mathbf{84.23 \pm \scriptstyle 0.52}$
& $\mathbf{72.75 \pm \scriptstyle 0.25}$
& $\mathbf{85.66 \pm \scriptstyle 0.89}$
& $\mathbf{84.34 \pm \scriptstyle 0.12}$
& $\mathbf{92.45 \pm \scriptstyle 0.17}$
& $\mathbf{87.79 \pm \scriptstyle 0.42}$
& $\mathbf{1.0}$ \\
\hline

\multirow{6}{*}{\rotatebox{90}{\textsc{Proximity}}}
& \textsc{Node2Vec}
& $75.62 \pm \scriptstyle 1.77$
& $49.68 \pm \scriptstyle 1.39$
& $79.42 \pm \scriptstyle 0.36$
& $78.63 \pm \scriptstyle 0.29$
& $89.83 \pm \scriptstyle 0.48$
& $85.64 \pm \scriptstyle 0.35$
& $5.3$ \\

& \textsc{GAE}
& $80.46 \pm \scriptstyle 0.94$
& $68.45 \pm \scriptstyle 0.78$
& $82.57 \pm \scriptstyle 0.17$
& $81.59 \pm \scriptstyle 0.19$
& $\mathbf{91.51 \pm \scriptstyle 0.39}$
& $80.25 \pm \scriptstyle 0.42$
& $3.3$ \\

& \textsc{VGAE}
& $\underline{80.62 \pm \scriptstyle 0.32}$
& $66.59 \pm \scriptstyle 1.04$
& $82.31 \pm \scriptstyle 0.35$
& $81.89 \pm \scriptstyle 0.18$
& $89.76 \pm \scriptstyle 0.50$
& $79.28 \pm \scriptstyle 0.66$
& $4.3$ \\

& \textsc{NCLA}
& $80.18 \pm \scriptstyle 0.80$
& $\mathbf{72.34 \pm \scriptstyle 0.80}$
& $82.65 \pm \scriptstyle 0.17$
& $\underline{82.89 \pm \scriptstyle 0.11}$
& $90.91 \pm \scriptstyle 0.33$
& $\underline{85.67 \pm \scriptstyle 0.40}$
& $\underline{2.7}$ \\

& \textsc{GraphPAE}
& $76.41 \pm \scriptstyle 0.50$
& $66.17 \pm \scriptstyle 0.29$
& $\underline{83.57 \pm \scriptstyle 0.39}$
& $81.32 \pm \scriptstyle 0.29$
& $\underline{91.37 \pm \scriptstyle 0.46}$
& $84.65 \pm \scriptstyle 0.15$
& $3.8$ \\

& \textsc{SS-UniGSSL}
& $\mathbf{83.54 \pm \scriptstyle 0.28}$
& $\underline{71.86 \pm \scriptstyle 0.69}$
& $\mathbf{83.81 \pm \scriptstyle 0.20}$
& $\mathbf{83.80 \pm \scriptstyle 0.25}$
& $91.12 \pm \scriptstyle 0.56$
& $\mathbf{85.92 \pm \scriptstyle 0.53}$
& $\mathbf{1.5}$ \\
\hline

\multirow{5}{*}{\rotatebox{90}{\textsc{Cluster}}}
& \textsc{GMM-VGAE*}
& $22.09 \pm \scriptstyle 1.44$
& $19.34 \pm \scriptstyle 0.73$
& $39.68 \pm \scriptstyle 0.33$
& $43.67 \pm \scriptstyle 0.35$
& $24.89 \pm \scriptstyle 1.24$
& $37.39 \pm \scriptstyle 0.17$
& $4.8$ \\

& \textsc{DGAE*}
& $30.19 \pm \scriptstyle 0.27$
& $20.27 \pm \scriptstyle 1.17$
& $40.08 \pm \scriptstyle 1.54$
& $44.52 \pm \scriptstyle 0.34$
& $25.01 \pm \scriptstyle 1.10$
& $37.58 \pm \scriptstyle 0.16$
& $3.8$ \\

& \textsc{DGCLUSTER*}
& $\underline{77.95 \pm \scriptstyle 1.20}$
& $\underline{55.71 \pm \scriptstyle 1.54}$
& $\underline{61.13 \pm \scriptstyle 0.29}$
& $\underline{75.49 \pm \scriptstyle 0.29}$
& $\underline{74.26 \pm \scriptstyle 0.60}$
& $\underline{75.23 \pm \scriptstyle 1.68}$
& $\underline{2.0}$ \\

& \textsc{DCGL}
& $36.05 \pm \scriptstyle 0.41$
& $27.24 \pm \scriptstyle 0.51$
& $50.38 \pm \scriptstyle 0.31$
& $70.05 \pm \scriptstyle 0.45$
& $25.09 \pm \scriptstyle 0.89$
& $37.31 \pm \scriptstyle 0.21$
& $3.3$ \\

& \textsc{SS-UniGSSL}
& $\mathbf{82.34 \pm \scriptstyle 0.85}$
& $\mathbf{68.05 \pm \scriptstyle 1.25}$
& $\mathbf{77.91 \pm \scriptstyle 0.19}$
& $\mathbf{81.04 \pm \scriptstyle 0.25}$
& $\mathbf{91.05 \pm \scriptstyle 0.19}$
& $\mathbf{80.00 \pm \scriptstyle 0.55}$
& $\mathbf{1.0}$ \\
\hline

\multirow{5}{*}{\rotatebox{90}{\textsc{Graph}}}
& \textsc{DGI}
& $81.76 \pm \scriptstyle 1.27$
& $68.93 \pm \scriptstyle 0.28$
& $\underline{84.38 \pm \scriptstyle 0.24}$
& $82.31 \pm \scriptstyle 0.21$
& $90.19 \pm \scriptstyle 0.54$
& $83.68 \pm \scriptstyle 0.54$
& $3.8$ \\

& \textsc{MVGRL}
& $84.02 \pm \scriptstyle 0.68$
& $\mathbf{71.65 \pm \scriptstyle 0.55}$
& $\mathbf{85.01 \pm \scriptstyle 0.27}$
& $\mathbf{84.28 \pm \scriptstyle 0.24}$
& $\mathbf{91.34 \pm \scriptstyle 0.57}$
& $\underline{85.53 \pm \scriptstyle 0.40}$
& $\mathbf{1.5}$ \\

& \textsc{LS-GCL}
& $83.22 \pm \scriptstyle 0.75$
& $65.60 \pm \scriptstyle 1.11$
& $81.82 \pm \scriptstyle 0.30$
& $\underline{83.26 \pm \scriptstyle 0.20}$
& $84.86 \pm \scriptstyle 0.82$
& $83.93 \pm \scriptstyle 0.99$
& $4.0$ \\

& \textsc{DGPM}
& $\underline{84.12 \pm \scriptstyle 0.33}$
& $71.11 \pm \scriptstyle 0.30$
& $82.30 \pm \scriptstyle 0.23$
& $82.24 \pm \scriptstyle 0.26$
& $90.35 \pm \scriptstyle 0.44$
& $83.65 \pm \scriptstyle 0.51$
& $3.7$ \\

& \textsc{SS-UniGSSL}
& $\mathbf{84.49 \pm \scriptstyle 0.51}$
& $\underline{71.58 \pm \scriptstyle 0.68}$
& $82.41 \pm \scriptstyle 0.28$
& $83.05 \pm \scriptstyle 0.23$
& $\underline{91.10 \pm \scriptstyle 0.28}$
& $\mathbf{85.60 \pm \scriptstyle 0.42}$
& $\underline{2.0}$ \\
\hline
\end{tabular}
\end{table}

\begin{table}[htp]
\centering
\fontsize{8}{9.6}\selectfont
\setlength{\tabcolsep}{1pt}
\renewcommand{\arraystretch}{0.95}
\caption{Performance on node clustering (NMI/ARI). AL denotes the Abstraction Level.}
\label{table_node_clustering}
\begin{tabular}{l|l|c|c|c|c|c|c|c}
\toprule
AL & Method & \cora & \citeseer & \pubmed & \dblp & \photo & \comp & \rank \\
\midrule
\multicolumn{9}{c}{\textsc{Node Clustering} (NMI/ARI)} \\
\hline

\multirow{5}{*}{\rotatebox{90}{\textsc{Node}}}
& \textsc{GRACE}
& $\underline{51.96/42.61}$
& $34.97/33.63$
& $25.64/23.78$
& $46.80/42.32$
& $\underline{51.98/39.18}$
& $45.82/24.50$
& $2.8$ \\

& \textsc{BGRL}
& $40.61/25.71$
& $20.26/17.36$
& $20.36/19.11$
& $10.12/09.51$
& $51.09/36.44$
& $41.58/27.91$
& $4.2$ \\

& \textsc{GCMAE}
& $31.11/17.83$
& $\underline{42.64/43.22}$
& $\underline{27.54/24.32}$
& $\underline{48.25/45.73}$
& $49.21/34.56$
& $\mathbf{51.12/32.86}$
& $\underline{2.8}$ \\

& \textsc{LOHA}
& $37.10/20.52$
& $40.19/34.78$
& $18.72/12.42$
& $40.29/32.47$
& $50.17/31.44$
& $45.21/28.85$
& $4.0$ \\

& \textsc{SS-UniGSSL}
& $\mathbf{58.74/56.11}$
& $\mathbf{43.71/44.57}$
& $\mathbf{33.82/30.35}$
& $\mathbf{50.15/48.35}$
& $\mathbf{55.34/37.53}$
& $\underline{47.81/33.45}$
& $\mathbf{1.2}$ \\
\hline

\multirow{6}{*}{\rotatebox{90}{\textsc{Proximity}}}
& \textsc{Node2Vec}
& $44.51/32.92$
& $24.17/07.87$
& $19.67/07.19$
& $21.48/11.58$
& $\underline{56.03/38.30}$
& $44.90/26.94$
& $5.0$ \\

& \textsc{GAE}
& $46.10/37.94$
& $32.41/29.60$
& $29.42/29.10$
& $32.31/29.50$
& $54.61/34.28$
& $43.45/24.58$
& $4.2$ \\

& \textsc{VGAE}
& $46.19/37.13$
& $31.27/28.97$
& $26.73/24.99$
& $31.65/26.04$
& $52.67/39.62$
& $41.28/23.06$
& $5.0$ \\

& \textsc{NCLA}
& $\underline{54.62/50.38}$
& $\underline{43.94/45.15}$
& $24.89/23.67$
& $\mathbf{36.34/38.69}$
& $\mathbf{57.04/42.48}$
& $\underline{50.68/35.60}$
& $\underline{2.2}$ \\

& \textsc{GraphPAE}
& $50.03/39.57$
& $35.24/30.80$
& $\underline{31.18/30.12}$
& $32.42/29.59$
& $54.25/35.30$
& $47.91/27.94$
& $3.2$ \\

& \textsc{SS-UniGSSL}
& $\mathbf{56.17/52.88}$
& $\mathbf{44.11/45.23}$
& $\mathbf{32.29/30.84}$
& $\underline{35.97/42.65}$
& $55.12/37.03$
& $\mathbf{51.77/35.24}$
& $\mathbf{1.5}$ \\
\hline

\multirow{5}{*}{\rotatebox{90}{\textsc{Cluster}}}
& \textsc{GMM-VGAE*}
& $02.68/02.10$
& $01.64/01.01$
& $12.74/11.84$
& $09.06/02.83$
& $02.13/01.07$
& $06.67/05.72$
& $4.7$ \\

& \textsc{DGAE*}
& $03.53/02.40$
& $05.38/04.80$
& $02.35/02.97$
& $06.35/07.44$
& $18.45/10.53$
& $08.23/03.81$
& $4.3$ \\

& \textsc{DGCLUSTER*}
& $\underline{50.10/29.40}$
& $\underline{24.35/10.94}$
& $\underline{26.08/15.67}$
& $32.21/14.24$
& $34.84/21.29$
& $\underline{17.21/06.01}$
& $\underline{2.3}$ \\

& \textsc{DCGL}
& $20.89/11.58$
& $14.65/12.99$
& $16.72/12.73$
& $\underline{35.47/42.24}$
& $\underline{35.11/23.82}$
& $15.13/08.31$
& $2.7$ \\

& \textsc{SS-UniGSSL}
& $\mathbf{54.22/50.06}$
& $\mathbf{40.07/39.97}$
& $\mathbf{32.54/28.79}$
& $\mathbf{38.74/44.78}$
& $\mathbf{48.41/33.58}$
& $\mathbf{22.90/17.94}$
& $\mathbf{1.0}$ \\
\hline

\multirow{5}{*}{\rotatebox{90}{\textsc{Graph}}}
& \textsc{DGI}
& $53.09/42.84$
& $23.17/18.00$
& $24.92/25.63$
& $35.25/35.19$
& $12.10/24.30$
& $32.32/19.77$
& $4.2$ \\

& \textsc{MVGRL}
& $52.43/47.35$
& $\underline{42.03/42.69}$
& $\underline{31.69/32.39}$
& $29.51/27.53$
& $40.62/24.78$
& $\underline{32.97/22.02}$
& $3.2$ \\

& \textsc{LS-GCL}
& $\underline{53.66/41.71}$
& $25.27/16.07$
& $25.06/23.38$
& $32.77/28.61$
& $16.37/23.84$
& $31.52/17.23$
& $3.7$ \\

& \textsc{DGPM}
& $53.19/47.89$
& $38.97/38.28$
& $27.66/28.38$
& $\underline{39.90/40.91}$
& $\underline{40.70/22.29}$
& $24.33/13.00$
& $\underline{3.0}$ \\

& \textsc{SS-UniGSSL}
& $\mathbf{53.74/50.00}$
& $\mathbf{44.05/45.01}$
& $\mathbf{35.63/33.46}$
& $\mathbf{44.54/42.56}$
& $\mathbf{41.75/23.24}$
& $\mathbf{36.66/25.54}$
& $\mathbf{1.0}$ \\
\hline
\end{tabular}
\end{table}
\begin{table}[htp]
\centering
\fontsize{8}{9.6}\selectfont
\setlength{\tabcolsep}{1pt}
\renewcommand{\arraystretch}{0.95}
\caption{Performance on link prediction (ROC-AUC). AL denotes the Abstraction Level.}
\label{table_link_prediction}
\begin{tabular}{l|l|c|c|c|c|c|c|c}
\toprule
AL & Method & \cora & \citeseer & \pubmed & \dblp & \photo & \comp & \rank \\
\midrule
\multicolumn{9}{c}{\textsc{Link Prediction} (ROC-AUC)} \\
\hline

\multirow{5}{*}{\rotatebox{90}{\textsc{Node}}}
& \textsc{GRACE}
& $83.86 \pm \scriptstyle 0.11$
& $\underline{93.09 \pm \scriptstyle 0.73}$
& $87.44 \pm \scriptstyle 1.03$
& $87.72 \pm \scriptstyle 0.04$
& $\underline{91.82 \pm \scriptstyle 0.12}$
& $88.58 \pm \scriptstyle 0.08$
& $3.0$ \\

& \textsc{BGRL}
& $\underline{87.82 \pm \scriptstyle 1.77}$
& $91.06 \pm \scriptstyle 0.78$
& $\underline{93.32 \pm \scriptstyle 0.35}$
& $87.31 \pm \scriptstyle 0.35$
& $85.24 \pm \scriptstyle 0.48$
& $84.42 \pm \scriptstyle 0.33$
& $3.5$ \\

& \textsc{GCMAE}
& $86.29 \pm \scriptstyle 0.20$
& $92.53 \pm \scriptstyle 0.52$
& $92.55 \pm \scriptstyle 0.37$
& $\underline{89.15 \pm \scriptstyle 0.21}$
& $87.12 \pm \scriptstyle 0.35$
& $\mathbf{91.89 \pm \scriptstyle 0.07}$
& $\underline{2.7}$ \\

& \textsc{LOHA}
& $82.28 \pm \scriptstyle 0.10$
& $89.12 \pm \scriptstyle 0.09$
& $86.48 \pm \scriptstyle 0.18$
& $84.54 \pm \scriptstyle 0.36$
& $88.02 \pm \scriptstyle 0.37$
& $84.04 \pm \scriptstyle 26$
& $4.7$ \\

& \textsc{SS-UniGSSL}
& $\mathbf{89.69 \pm \scriptstyle 0.24}$
& $\mathbf{94.01 \pm \scriptstyle 0.03}$
& $\mathbf{94.59 \pm \scriptstyle 0.37}$
& $\mathbf{90.31 \pm \scriptstyle 0.19}$
& $\mathbf{91.97 \pm \scriptstyle 0.31}$
& $\underline{90.72 \pm \scriptstyle 0.15}$
& $\mathbf{1.2}$ \\
\hline

\multirow{6}{*}{\rotatebox{90}{\textsc{Proximity}}}
& \textsc{Node2Vec}
& $86.94 \pm \scriptstyle 1.17$
& $79.71 \pm \scriptstyle 1.57$
& $81.06 \pm \scriptstyle 0.51$
& $91.93 \pm \scriptstyle 0.17$
& $91.66 \pm \scriptstyle 0.08$
& $91.74 \pm \scriptstyle 0.09$
& $5.3$ \\

& \textsc{GAE}
& $90.24 \pm \scriptstyle 0.74$
& $88.59 \pm \scriptstyle 0.81$
& $95.60 \pm \scriptstyle 0.17$
& $94.57 \pm \scriptstyle 0.43$
& $92.06 \pm \scriptstyle 0.22$
& $91.29 \pm \scriptstyle 0.30$
& $4.0$ \\

& \textsc{VGAE}
& $89.88 \pm \scriptstyle 1.21$
& $88.85 \pm \scriptstyle 0.37$
& $\mathbf{96.33 \pm \scriptstyle 0.39}$
& $\mathbf{95.84 \pm \scriptstyle 0.32}$
& $\mathbf{95.02 \pm \scriptstyle 0.57}$
& $\mathbf{94.09 \pm \scriptstyle 0.10}$
& $\underline{2.0}$ \\

& \textsc{NCLA}
& $\underline{91.59 \pm \scriptstyle 0.30}$
& $\underline{90.89 \pm \scriptstyle 0.25}$
& $95.42 \pm \scriptstyle 0.29$
& $94.89 \pm \scriptstyle 0.12$
& $93.05 \pm \scriptstyle 0.52$
& $91.42 \pm \scriptstyle 0.21$
& $3.0$ \\

& \textsc{GraphPAE}
& $88.23 \pm \scriptstyle 0.17$
& $90.26 \pm \scriptstyle 0.17$
& $93.75 \pm \scriptstyle 0.20$
& $92.43 \pm \scriptstyle 0.09$
& $82.44 \pm \scriptstyle 0.24$
& $86.39 \pm \scriptstyle 0.33$
& $5.0$ \\

& \textsc{SS-UniGSSL}
& $\mathbf{93.36 \pm \scriptstyle 0.32}$
& $\mathbf{92.93 \pm \scriptstyle 0.46}$
& $\underline{95.93 \pm \scriptstyle 0.02}$
& $\underline{95.53 \pm \scriptstyle 0.12}$
& $\underline{94.78 \pm \scriptstyle 0.26}$
& $\underline{93.98 \pm \scriptstyle 0.22}$
& $\mathbf{1.7}$ \\
\hline

\multirow{5}{*}{\rotatebox{90}{\textsc{Cluster}}}
& \textsc{GMM-VGAE*}
& $50.78 \pm \scriptstyle 2.23$
& $48.47 \pm \scriptstyle 1.04$
& $49.52 \pm \scriptstyle 0.07$
& $50.02 \pm \scriptstyle 0.44$
& $49.97 \pm \scriptstyle 0.28$
& $49.94 \pm \scriptstyle 0.41$
& $5.0$ \\

& \textsc{DGAE*}
& $69.37 \pm \scriptstyle 0.95$
& $62.42 \pm \scriptstyle 0.04$
& $\underline{89.25 \pm \scriptstyle 0.01}$
& $78.06 \pm \scriptstyle 0.01$
& $\underline{81.27 \pm \scriptstyle 0.01}$
& $\underline{83.50 \pm \scriptstyle 0.01}$
& $3.0$ \\

& \textsc{DGCLUSTER*}
& $\mathbf{84.04 \pm \scriptstyle 0.89}$
& $\mathbf{85.70 \pm \scriptstyle 0.52}$
& $88.97 \pm \scriptstyle 0.17$
& $81.21 \pm \scriptstyle 0.34$
& $\mathbf{90.64 \pm \scriptstyle 0.12}$
& $\mathbf{84.53 \pm \scriptstyle 0.47}$
& $\mathbf{1.7}$ \\

& \textsc{DCGL}
& $76.38 \pm \scriptstyle 0.88$
& $63.61 \pm \scriptstyle 0.27$
& $78.43 \pm \scriptstyle 0.09$
& $\underline{81.50 \pm \scriptstyle 0.54}$
& $73.83 \pm \scriptstyle 0.37$
& $80.86 \pm \scriptstyle 0.49$
& $3.3$ \\

& \textsc{SS-UniGSSL}
& $\underline{79.08 \pm \scriptstyle 0.42}$
& $\underline{73.87 \pm \scriptstyle 0.09}$
& $\mathbf{93.01 \pm \scriptstyle 0.46}$
& $\mathbf{81.93 \pm \scriptstyle 2.21}$
& $77.84 \pm \scriptstyle 0.02$
& $81.35 \pm \scriptstyle 0.12$
& $\underline{2.0}$ \\
\hline

\multirow{5}{*}{\rotatebox{90}{\textsc{Graph}}}
& \textsc{DGI}
& $81.41 \pm \scriptstyle 0.14$
& $87.64 \pm \scriptstyle 0.06$
& $\underline{94.28 \pm \scriptstyle 0.04}$
& $\underline{89.28 \pm \scriptstyle 0.36}$
& $87.09 \pm \scriptstyle 0.26$
& $86.12 \pm \scriptstyle 0.45$
& $3.3$ \\

& \textsc{MVGRL}
& $82.62 \pm \scriptstyle 1.15$
& $86.55 \pm \scriptstyle 1.05$
& $92.32 \pm \scriptstyle 1.36$
& $84.46 \pm \scriptstyle 1.90$
& $\underline{88.32 \pm \scriptstyle 0.02}$
& $\underline{87.99 \pm \scriptstyle 1.12}$
& $3.5$ \\

& \textsc{LS-GCL}
& $\mathbf{85.45 \pm \scriptstyle 0.13}$
& $88.32 \pm \scriptstyle 0.47$
& $89.10 \pm \scriptstyle 0.75$
& $88.46 \pm \scriptstyle 0.47$
& $82.19 \pm \scriptstyle 0.17$
& $86.82 \pm \scriptstyle 0.84$
& $3.3$ \\

& \textsc{DGPM}
& $\underline{84.50 \pm \scriptstyle 0.63}$
& $\underline{90.58 \pm \scriptstyle 0.18}$
& $93.19 \pm \scriptstyle 0.78$
& $87.43 \pm \scriptstyle 0.27$
& $84.60 \pm \scriptstyle 0.66$
& $81.73 \pm \scriptstyle 0.93$
& $\underline{3.3}$ \\

& \textsc{SS-UniGSSL}
& $81.88 \pm \scriptstyle 0.44$
& $\mathbf{91.67 \pm \scriptstyle 0.13}$
& $\mathbf{94.86 \pm \scriptstyle 0.16}$
& $\mathbf{90.11 \pm \scriptstyle 1.16}$
& $\mathbf{89.03 \pm \scriptstyle 0.28}$
& $\mathbf{90.64 \pm \scriptstyle 0.53}$
& $\mathbf{1.5}$ \\
\hline
\end{tabular}
\end{table}

In Tables \ref{table_node_classification}, \ref{table_node_clustering}, and \ref{table_link_prediction}, we present a comprehensive performance evaluation of the \textsc{SS-UniGSSL} model alongside various baselines. Our evaluation encompasses three distinct downstream tasks and spans over six datasets. The models are systematically categorized within the table based on their graph abstraction levels. We report the average rank of each approach relative to other baselines within the same level and across the datasets. Based on this ranking, we can assess the method's capacity to achieve strong generalization and to learn transferable intrinsic patterns. Our analysis leads to the identification of specific trends, which are outlined as follows:

\paragraph{Observation 1} As we can see from Tables \ref{table_node_classification}, \ref{table_node_clustering}, and \ref{table_link_prediction}, no single abstraction level can achieve the best results for every downstream task. Specifically, node-level self-supervision is particularly effective for node classification because it treats each node as a distinct instance and separates it from negatives. This aspect is beneficial in graphs where nodes possess unique properties crucial for classification. The proximity-level training strategies yield the most competitive results for link prediction. In link prediction, the goal is to predict whether a link should exist between two nodes. Proximity-based methods are well suited to this task because they capture local structure and node closeness. Prior work~\cite{paper40,paper41} shows that cluster-level self-supervision is highly competitive for clustering when paired with an auxiliary task. It focuses on grouping node embeddings that are more densely distributed closer to each other. Such a strategy mirrors the primary goal of the clustering task. However, {Table~\ref{table_node_clustering}} reveals a notable limitation: the clustering-level self-supervised training tends to fail drastically if implemented in isolation, without support from an auxiliary task at a different abstraction level. For instance, DGAE* and GMM-VGAE* show the lowest clustering results due to their reliance on randomly constructed pseudo-labels at the beginning. In contrast, \textsc{SS-UniGSSL (cluster)} stands out by achieving competitive results in clustering tasks, even without auxiliary tasks. This aspect largely stems from the use of data augmentation techniques, which help to capture the data semantics. As for the graph-level self-supervision strategies, they have been successfully used in solving the graph classification task \cite{paper30}. In conclusion, the provided analysis suggests that single-task self-supervised learning is not sufficient to achieve strong task generalization. Approaches that solve a single pretext task are narrow experts. Thus, multiple objectives should be considered to learn complementary information.

\paragraph{Observation 2} In terms of task-specific performance, we can see that \textsc{SS-UniGSSL} is competitive with state-of-the-art GSSL methods at each abstraction level and outperforms them in several cases. For instance, the improvement brought by \textsc{SS-UniGSSL (proximity)} compared with the second best proximity-based method, GAE, on \citeseer in node classification is over $3\%$. Across abstraction levels and downstream tasks, \textsc{SS-UniGSSL} achieves the top rank in most cases, showing consistent superiority over competing methods. These results indicate that the unified formulation can achieve strong task generalization without adversarial training (DGI and MVGRL), quadratic graph-reconstruction costs (GAE and VGAE), training and synchronizing two graph encoders (BGRL), imposing a specific latent distribution (GMM-VGAE), or solving complex pretext tasks. These results motivate studying the synergy between abstraction levels in {a multi-stage GSSL setting} using the unified formulation.

{The unified objective and fixed augmentation pipeline provide a common basis for composing abstraction levels and examining representation evolution across stages. The results support its effectiveness as a basis for further analysis. We next study these transitions geometrically. The extended discussion is retained in {{SM Appendix~O}}.}

\section{A Geometric Study}
\label{sec2}

In this section, we explore the dual-stage GSSL paradigm from a geometric perspective. Our investigation focuses on the interplay between pretraining and finetuning. We analyze how the  Intrinsic Dimension (ID) and
Linear Intrinsic Dimension (LID) of latent manifolds evolve throughout the training process. Our exploration is anchored in two aspects. First, we examine the twelve pairwise combinations of distinct graph abstraction levels under the proposed unified formulation. Sec.~\ref{sec1} establishes the sufficiency of this formulation relative to state-of-the-art self-supervision tasks. We pay particular attention to the transitional regime between two stages, and we measure the ID and LID of latent manifolds. Second, we evaluate the downstream tasks' performance for all combinations of dual-stage GSSL compared with single-stage training. %
The geometric study aims to uncover potential distortions that could impede the learning process and lead to substantial degradation in downstream performance.

To analyze the evolution of latent-space geometry across abstraction levels, we track the ID and LID of the learned manifolds. We estimate the ID using TwoNN \cite{paper4} and compute LID via PCA as the number of principal components capturing a fixed proportion of variance. These quantities track latent-manifold transformations, especially during dual-stage transitions. Further details on ID and LID estimation methods, along with their geometric interpretation, are provided in {{SM Appendix E}}. 

\subsection{Experimental Settings}

We conduct a comprehensive suite of experiments across diverse datasets and downstream tasks to investigate dual-stage unified GSSL, referred to as \textsc{DS-UniGSSL}. In the first experiment, \textsc{DS-UniGSSL} is evaluated across all combinations of abstraction levels (i.e., \textsc{node}$\rightarrow$\textsc{proximity}, \textsc{node}$\rightarrow$\textsc{cluster}, \textsc{node}$\rightarrow$\textsc{graph}, \textsc{proximity}$\rightarrow$\textsc{node}, \textsc{proximity}$\rightarrow$\textsc{cluster}, \textsc{proximity}$\rightarrow$ \textsc{graph}, %
\textsc{cluster}$\rightarrow$\textsc{node}, \textsc{cluster}$\rightarrow$\textsc{proximity}, \textsc{cluster}$\rightarrow$\textsc{graph}, %
\textsc{graph}$\rightarrow$ \textsc{node}, \textsc{graph}$\rightarrow$\textsc{proximity}, \textsc{graph}$\rightarrow$\textsc{cluster}), and its performance is compared to that of \textsc{SS-UniGSSL}. This comparison offers insights into the generalizability and task performance of the dual-stage framework in relation to the single-stage baseline. The second experiment focuses on the evolution of the latent manifolds' ID and LID across abstraction levels in \textsc{DS-UniGSSL}. This analysis aims to identify geometric distortions that may arise and to determine the combinations where they emerge most prominently, enabling a clearer understanding of the limitations of dual-stage training.

\subsection{Results}

\begin{table}[htp]
\centering

\fontsize{8}{9.6}\selectfont
\setlength{\tabcolsep}{1pt}
\renewcommand{\arraystretch}{0.95}

\caption{Performance and task generalization of the single-stage unified GSSL (\textsc{SS-UniGSSL}) framework and the dual-stage unified GSSL framework (\textsc{DS-UniGSSL}). N, P, C, and G denote Node, Proximity, Cluster, and Graph, respectively.}
\label{table_2}
\begin{tabular}{l|c|c|c|c|c|c|c}
\toprule
 Method & \cora & \citeseer & \pubmed & \dblp & \photo & \comp  & \rank \\ 
\midrule
                                                               
\multicolumn{8}{c}{\textsc{Node Classification} (Accuracy)} \\ \hline

 \textsc{SS-UniGSSL (N)} & $\underline{84.23 \pm \scriptstyle 0.52}$  & $\textbf{72.75} \pm \scriptstyle \textbf{0.25}$ & $\textbf{85.66} \pm \scriptstyle \textbf{0.89}$ & $\textbf{84.34} \pm \scriptstyle \textbf{0.12}$ & $\textbf{92.45} \pm \scriptstyle \textbf{0.17}$ & $\textbf{87.79} \pm \scriptstyle \textbf{0.42}$ & \textbf{1.1} \\
                                       \textsc{SS-UniGSSL (P)} & $83.54\pm \scriptstyle 0.28$ & $\underline{71.86} \pm \scriptstyle \underline{0.69}$ & $\underline{83.81 \pm \scriptstyle 0.20}$ & $\underline{83.80 \pm \scriptstyle 0.25}$ & $\underline{91.12 \pm \scriptstyle 0.56}$ & $\underline{85.92 \pm \scriptstyle 0.53}$ & \underline{2.2} \\
                                       \textsc{SS-UniGSSL (C)} & $82.34 \pm \scriptstyle 0.85$ & $68.05 \pm \scriptstyle 1.25$ & $77.91 \pm \scriptstyle 0.19$ & $81.04 \pm \scriptstyle 0.25$ & $91.05 \pm \scriptstyle 0.19$ & $80.00 \pm \scriptstyle 0.55$ & 4.0 \\
                                       \textsc{SS-UniGSSL (G)} & $\textbf{84.49} \pm \scriptstyle \textbf{0.51}$ & $71.58 \pm \scriptstyle 0.68$ & $82.41 \pm \scriptstyle 0.28$ & $83.05 \pm \scriptstyle 0.23$ & $91.10 \pm \scriptstyle 0.28$ & $85.60\pm \scriptstyle 0.42$ & 2.7 \\ \hline 

 \textsc{DS-UniGSSL (N$\rightarrow$P)} & $84.40 \pm \scriptstyle 0.51$ & $\textbf{72.85} \pm \scriptstyle \textbf{0.70} $ & $\textbf{85.10} \pm \scriptstyle \textbf{0.26}$ & $84.55 \pm \scriptstyle 0.11$ & $92.42 \pm \scriptstyle 0.38$ & $\underline{86.83 \pm \scriptstyle 0.16}$ & 3.7 \\ 
                                      \textsc{DS-UniGSSL (N$\rightarrow$C)} & $\underline{85.05 \pm \scriptstyle 0.58}$ & $ \underline{72.67 \pm \scriptstyle 0.18}$ & $\underline{84.88 \pm \scriptstyle 0.16}$ & $ \underline{84.64 \pm \scriptstyle 0.09} $ & $92.43  \pm \scriptstyle 0.33$ & $85.81  \pm \scriptstyle 0.79$ & \textbf{3.0}  \\  
                                      \textsc{DS-UniGSSL (N$\rightarrow$G)} & $\textbf{85.08} \pm \scriptstyle \textbf{0.82}$ & $72.32 \pm \scriptstyle 0.62$ & $84.67 \pm \scriptstyle 0.19$ & $84.46 \pm \scriptstyle 0.17$ & $ \textbf{92.71} \pm \scriptstyle \textbf{0.37} $ & $86.15 \pm \scriptstyle 0.46$ & 3.3  \\  
                                      \textsc{DS-UniGSSL (P$\rightarrow$N)} & $ 84.89 \pm \scriptstyle 0.92$ & $ 72.63 \pm \scriptstyle 0.51$ & $84.12 \pm \scriptstyle 0.14$ & $ 84.57 \pm \scriptstyle 0.17$ & $ \underline{92.49 \pm \scriptstyle 0.29} $ & $\textbf{87.31} \pm \scriptstyle \textbf{0.39}$ &  \underline{3.0} \\
                                      \textsc{DS-UniGSSL (P$\rightarrow$C)} & $ 84.50 \pm \scriptstyle 0.18$ & $ 70.84 \pm \scriptstyle 0.87$ & $ 83.87 \pm \scriptstyle 0.13 $ & $\textbf{84.68} \pm \scriptstyle \textbf{0.21}$ & $91.58 \pm \scriptstyle 0.37$ & $84.62 \pm \scriptstyle 0.68$ & 7.1 \\  
                                      \textsc{DS-UniGSSL (P$\rightarrow$G)} & $84.08  \pm \scriptstyle 0.50$ & $71.31 \pm \scriptstyle 0.63$ & $ 83.84 \pm \scriptstyle 0.13 $ & $ 84.46 \pm \scriptstyle 0.14$ & $91.64 \pm \scriptstyle 0.28$ & $84.54  \pm \scriptstyle 0.46$ &  9.0 \\  
                                      \textsc{DS-UniGSSL (C$\rightarrow$N)} & $ 84.42 \pm \scriptstyle 0.64$ & $ 70.07 \pm \scriptstyle 0.44$ & $84.74 \pm \scriptstyle 0.11$ & $84.44 \pm \scriptstyle 0.09$ & $ 92.42 \pm \scriptstyle 0.43$ & $86.71 \pm \scriptstyle 0.47$ & 6.2 \\
                                      \textsc{DS-UniGSSL (C$\rightarrow$P)} & $84.28 \pm \scriptstyle 0.67$ & $ 72.18 \pm \scriptstyle 0.91$ & $ 83.28 \pm \scriptstyle 0.12 $ & $84.40 \pm  \scriptstyle 0.18$ & $91.75 \pm \scriptstyle 0.23$ & $85.55 \pm \scriptstyle 0.77$ & 8.2 \\
                                      \textsc{DS-UniGSSL (C$\rightarrow$G)} & $84.34  \pm \scriptstyle 0.38$ & $ 71.77  \pm \scriptstyle 0.96$ & $ 81.98 \pm \scriptstyle 0.12$ & $ 83.22 \pm \scriptstyle 0.20$ & $ 91.80 \pm \scriptstyle 0.25$ & $84.21 \pm \scriptstyle 0.33$ & 9.8 \\
                                      \textsc{DS-UniGSSL (G$\rightarrow$N)} & $84.59 \pm \scriptstyle 0.62$ & $72.50 \pm \scriptstyle 1.06$ & $84.55 \pm \scriptstyle 0.17$ & $84.43 \pm \scriptstyle 0.31$ & $92.45 \pm \scriptstyle 0.28$ & $85.88 \pm \scriptstyle 0.42$ & 5.0 \\
                                      \textsc{DS-UniGSSL (G$\rightarrow$P)} & $ 84.71 \pm \scriptstyle 0.40 $ & $ 72.01 \pm \scriptstyle 0.62 $ & $ 82.98 \pm \scriptstyle 0.14 $ & $ 84.23 \pm \scriptstyle 0.07 $ & $ 91.06 \pm \scriptstyle 0.35 $ & $ 84.00 \pm \scriptstyle 0.37 $ & 8.8 \\
                                      \textsc{DS-UniGSSL (G$\rightarrow$C)} & $84.14  \pm \scriptstyle 0.74$ & $71.53 \pm \scriptstyle 0.73$ & $82.25 \pm \scriptstyle 0.17$ & $83.55 \pm \scriptstyle 0.34$ & $90.84   \pm \scriptstyle 0.49$ & $83.34  \pm \scriptstyle 0.48$ & 10.8 \\ \hline 

\multicolumn{8}{c}{\textsc{Node Clustering} (NMI/ARI)} \\ \hline

 \textsc{SS-UniGSSL (N)} & $\textbf{58.74/56.11}$ & $43.71/44.57$ & $\underline{33.82/30.35}$ & $\textbf{50.15/48.35}$ & $\textbf{55.34/37.53}$ & $\underline{47.81/33.45}$ & \textbf{1.7} \\
                                       \textsc{SS-UniGSSL (P)} & $\underline{56.17/52.88}$ & $\textbf{44.11/45.23}$ & $32.29/30.84$ & $35.97/42.65$ & $\underline{55.12/37.03}$ & $\textbf{51.77/35.24}$ & \underline{2.3} \\ 
                                       \textsc{SS-UniGSSL (C)} & $54.22/50.06$ & $40.07/39.97$ & $32.54/28.79$ & $38.74/44.78$ & $48.41/33.58$ & $22.90/17.94$ & 3.3 \\ 
                                       \textsc{SS-UniGSSL (G)} & $53.74/50.00$ & $\underline{44.05/45.01}$ & $\textbf{35.63/33.46}$ & $\underline{44.54/42.56}$ & $41.75/23.24$ & $36.66/25.54$ & 3.5 \\  \hline 

 \textsc{DS-UniGSSL (N$\rightarrow$P)} & $58.72 / 55.40$ & $ 43.50 / 43.67 $ & $ 36.06 / 33.84 $ & $ \textbf{52.62/53.44} $ & $ \textbf{62.42/45.79} $ & $ \textbf{53.21/50.65} $ & \textbf{2.7} \\ 
                                      \textsc{DS-UniGSSL (N$\rightarrow$C)} & $\textbf{60.40/54.17}$ & $43.03/44.00$ & $33.23/29.40$ & $\underline{52.21/57.70}$ & $58.16/39.25$ & $49.98/33.62$ &  \underline{3.7} \\  
                                      \textsc{DS-UniGSSL (N$\rightarrow$G)} & $ \underline{59.63 / 54.99} $ & $ \textbf{45.38/46.38} $ & $ \underline{37.22 / 33.05} $ & $ 51.47 / 52.93 $ & $ 49.88 / 26.73 $ & $ 46.97 / 30.43 $ &  4.8 \\  
                                      \textsc{DS-UniGSSL (P$\rightarrow$N)} & $ 56.19 / 51.19 $ & $ 42.76 / 43.72 $ & $ \textbf{39.79/35.41} $ & $ 51.98 / 52.13 $ & $ 54.34 / 40.05 $ & $ \underline{50.45 / 36.38} $ &  4.5 \\
                                      \textsc{DS-UniGSSL (P$\rightarrow$C)} & $ 56.51 / 50.64 $ & $ 42.50 / 43.39 $ & $ 32.33 / 28.96 $ & $ 49.58 / 45.60 $ & $ 55.81 / 40.30 $ & $ 48.96 / 35.10 $ &  7.7 \\  
                                      \textsc{DS-UniGSSL (P$\rightarrow$G)} & $ 57.84 / 52.40 $ & $ \underline{45.15 / 45.49} $ & $ 35.61 / 33.66 $ & $ 48.09 / 44.78 $ & $ 49.77 / 28.45 $ & $ 49.94 / 43.15 $ &  6.7 \\  
                                      \textsc{DS-UniGSSL (C$\rightarrow$N)} & $ 59.10 / 56.01 $ & $ 41.44 / 42.03 $ & $ 37.00 / 31.99 $ & $ 50.90 / 51.42 $ & $ 54.21 / 39.41 $ & $ 49.32 / 34.96 $ & 5.8 \\
                                      \textsc{DS-UniGSSL (C$\rightarrow$P)} & $ 58.51 / 53.82 $ & $ 42.60 / 43.35 $ & $ 34.72 / 32.41 $ & $ 48.70 / 49.81 $ & $ \underline{58.83 / 43.62} $ & $ 49.73 / 34.98 $ & 6.0 \\
                                      \textsc{DS-UniGSSL (C$\rightarrow$G)} & $ 59.28 / 54.87 $ & $ 44.33 / 45.37 $ & $ 33.04 / 30.21 $ & $ 48.74 / 47.18 $ & $ 50.58 / 35.13 $ & $ 42.27 / 28.84 $ & 7.3 \\
                                      \textsc{DS-UniGSSL (G$\rightarrow$N)} & $ 57.52 / 52.60 $ & $ 42.14 / 41.96 $ & $ 33.54 / 29.13 $ & $ 50.12 / 46.29 $ & $ 53.27 / 31.94 $ & $ 48.79 / 35.47 $ & 7.7 \\
                                      \textsc{DS-UniGSSL (G$\rightarrow$P)} & $ 54.90 / 49.72 $ & $ 41.94 / 41.89 $ & $ 28.14 / 29.13 $ & $ 50.35 / 53.54 $ & $ 52.59 / 35.43 $ & $ 47.03 / 47.70 $ & 9.3 \\
                                      \textsc{DS-UniGSSL (G$\rightarrow$C)} & $ 53.96 / 50.85 $ & $ 40.28 / 37.95 $ & $ 29.04 / 28.49 $ & $ 37.83 / 41.36 $ & $ 38.00 / 20.49 $ & $ 32.56 / 23.93 $ & 11.8  \\
                                     \hline

\multicolumn{8}{c}{\textsc{Link Prediction} (ROC-AUC)} \\ \hline

 \textsc{SS-UniGSSL (N)} & $\underline{89.69 \pm \scriptstyle 0.24}$ & $\textbf{94.01} \pm \scriptstyle \textbf{0.03}$ & $94.59 \pm \scriptstyle 0.37$ & $\underline{90.31 \pm \scriptstyle 0.19}$ & $\underline{91.97 \pm \scriptstyle 0.31}$ & $\underline{90.72 \pm \scriptstyle 0.15}$ & \underline{1.9} \\
                                       \textsc{SS-UniGSSL (P)} & $\textbf{93.36} \pm \scriptstyle \textbf{0.32}$ & $\underline{92.93 \pm \scriptstyle 0.46}$ & $\textbf{95.93} \pm \scriptstyle \textbf{0.02}$ & $\textbf{95.53} \pm \scriptstyle \textbf{0.12}$ & $\textbf{94.78} \pm \scriptstyle \textbf{0.26}$ & $\textbf{93.98} \pm \scriptstyle \textbf{0.22}$ & \textbf{1.2} \\
                                       \textsc{SS-UniGSSL (C)} & $79.08 \pm \scriptstyle 0.42$ & $73.87 \pm \scriptstyle 0.09$ & $93.01 \pm \scriptstyle 0.46$ & $81.93 \pm \scriptstyle 2.21$ & $77.84 \pm \scriptstyle 0.02$ & $81.35 \pm \scriptstyle 0.12$ & 3.8 \\ 
                                       \textsc{SS-UniGSSL (G)} & $81.88 \pm \scriptstyle 0.44$ & $91.67 \pm \scriptstyle 0.13$ & $\underline{94.86 \pm \scriptstyle 0.16}$ & $90.11 \pm \scriptstyle 1.16$ & $89.03 \pm \scriptstyle 0.28$ & $90.64 \pm \scriptstyle 0.53$ & 2.8 \\  \hline 

 \textsc{DS-UniGSSL (N$\rightarrow$P)} & $ 91.90 \pm \scriptstyle 0.07 $ & $ 95.37 \pm \scriptstyle 0.01 $ & $ 96.14 \pm \scriptstyle 0.01 $ & $ 95.96 \pm \scriptstyle 0.02 $ & $ 96.30 \pm \scriptstyle 0.16 $ & $ \textbf{94.74} \pm \scriptstyle \textbf{0.10} $ & \underline{3.7} \\ 
                                      \textsc{DS-UniGSSL (N$\rightarrow$C)} & $ \textbf{96.59} \pm \scriptstyle \textbf{0.07} $ & $ \textbf{97.97} \pm \scriptstyle \textbf{0.08} $ & $ 95.89 \pm \scriptstyle 0.02 $ & $ \underline{96.53 \pm \scriptstyle 0.35} $ & $ 95.83 \pm \scriptstyle 0.18 $ & $ 91.36 \pm \scriptstyle 0.20 $ & 4.2 \\  
                                      \textsc{DS-UniGSSL (N$\rightarrow$G)} & $ 96.15 \pm \scriptstyle 0.01 $ & $ \underline{97.33 \pm \scriptstyle 0.18} $ & $ 95.92 \pm \scriptstyle 0.01 $ & $ \textbf{96.99} \pm \scriptstyle \textbf{0.01} $ & $ 96.31 \pm \scriptstyle 0.01 $ & $ 93.12 \pm \scriptstyle 0.09 $ & \textbf{3.5} \\
                                      \textsc{DS-UniGSSL (P$\rightarrow$N)} & $ 91.24 \pm \scriptstyle 0.01 $ & $ 95.06 \pm \scriptstyle 0.05 $ & $ 96.08 \pm \scriptstyle 0.01 $ & $ 95.66 \pm \scriptstyle 0.04 $ & $ \textbf{96.58} \pm \scriptstyle \textbf{0.37} $ & $ \underline{94.67 \pm \scriptstyle 0.18} $ & 4.3 \\ 
                                      \textsc{DS-UniGSSL (P$\rightarrow$C)} & $ 95.87 \pm \scriptstyle 0.06 $ & $ 94.63 \pm \scriptstyle 0.61 $ & $ 95.16 \pm \scriptstyle 0.38 $ & $ 95.42 \pm \scriptstyle 0.13 $ & $ 91.25 \pm \scriptstyle 0.56 $ & $ 93.34 \pm \scriptstyle 0.01 $ & 	6.8 \\  
                                      \textsc{DS-UniGSSL (P$\rightarrow$G)} & $ \underline{96.44 \pm \scriptstyle 0.03} $ & $ 96.18 \pm \scriptstyle 0.01 $ & $ 95.39 \pm \scriptstyle 0.05 $ & $ 95.86 \pm \scriptstyle 0.01 $ & $ 94.01 \pm \scriptstyle 0.37 $ & $ 92.90 \pm \scriptstyle 0.86 $ & 5.3 \\  
                                      \textsc{DS-UniGSSL (C$\rightarrow$N)} & $ 91.42 \pm \scriptstyle 0.05 $ & $ 94.99 \pm \scriptstyle 0.04 $ & $ \underline{96.88 \pm \scriptstyle 0.09} $ & $ 90.24 \pm \scriptstyle 0.01 $ & $ \underline{96.37 \pm \scriptstyle 0.34} $ & $ 93.29 \pm \scriptstyle 0.12 $ & 5.7 \\
                                      \textsc{DS-UniGSSL (C$\rightarrow$P)} & $ 91.06 \pm \scriptstyle 0.25 $ & $ 93.89 \pm \scriptstyle 0.14 $ & $ 94.99 \pm \scriptstyle 0.20 $ & $ 89.17 \pm \scriptstyle 0.08 $ & $ 95.38 \pm \scriptstyle 0.12 $ & $ 94.31 \pm \scriptstyle 0.07 $ & 8.3 \\
                                      \textsc{DS-UniGSSL (C$\rightarrow$G)} & $ 93.06 \pm \scriptstyle 0.29 $ & $ 91.24 \pm \scriptstyle 0.03 $ & $ 91.67 \pm \scriptstyle 0.01 $ & $ 85.88 \pm \scriptstyle 0.10 $ & $ 89.51 \pm \scriptstyle 3.76 $ & $ 87.19 \pm \scriptstyle 1.27 $ & 10.5 \\
                                       \textsc{DS-UniGSSL (G$\rightarrow$N)} & $ 90.82 \pm \scriptstyle 0.02 $ & $ 94.14 \pm \scriptstyle 0.25 $ & $ \textbf{97.25} \pm \scriptstyle \textbf{0.12} $ & $ 92.98 \pm \scriptstyle 1.92 $ & $ 92.38 \pm \scriptstyle 2.32 $ & $ 93.78 \pm \scriptstyle 0.11 $ & 7.0 \\
                                      \textsc{DS-UniGSSL (G$\rightarrow$P)} & $ 90.76 \pm \scriptstyle 0.02 $ & $ 94.38 \pm \scriptstyle 0.13 $ & $ 94.70 \pm \scriptstyle 0.06 $ & $ 91.00 \pm \scriptstyle 0.08 $ & $ 93.44 \pm \scriptstyle 1.42 $ & $ 93.04 \pm \scriptstyle 0.87 $ & 9.3 \\
                                      \textsc{DS-UniGSSL (G$\rightarrow$C)} & $ 92.41 \pm \scriptstyle 0.04 $ & $ 94.76 \pm \scriptstyle 0.69 $ & $ 92.73 \pm \scriptstyle 1.18 $ & $ 91.51 \pm \scriptstyle 0.13 $ & $ 88.60 \pm \scriptstyle 0.66 $ & $ 83.58 \pm \scriptstyle 1.87 $ & 9.3 \\ \hline

\end{tabular} 

\end{table}

\begin{figure}[h]
  \centering
  \captionsetup[subfigure]{labelformat=empty}

     \includegraphics[width=\linewidth]{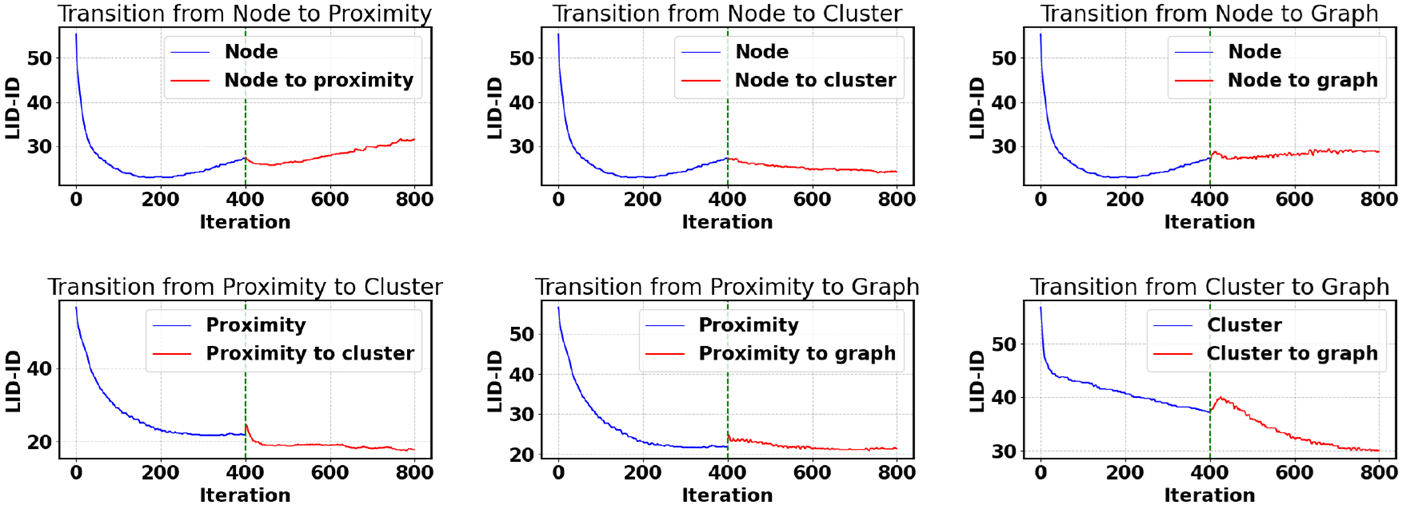}

  \caption{Evolution of ({LID--ID}) during training of \textsc{DS-UniGSSL} on the Cora dataset, highlighting geometric distortions introduced by transitions between abstraction levels without filtering.}
  \label{fig:LID_ID_Cora_without_filtering}
\end{figure}

\begin{figure}[h]
  \centering
  \captionsetup[subfigure]{labelformat=empty}

     \includegraphics[width=\linewidth]{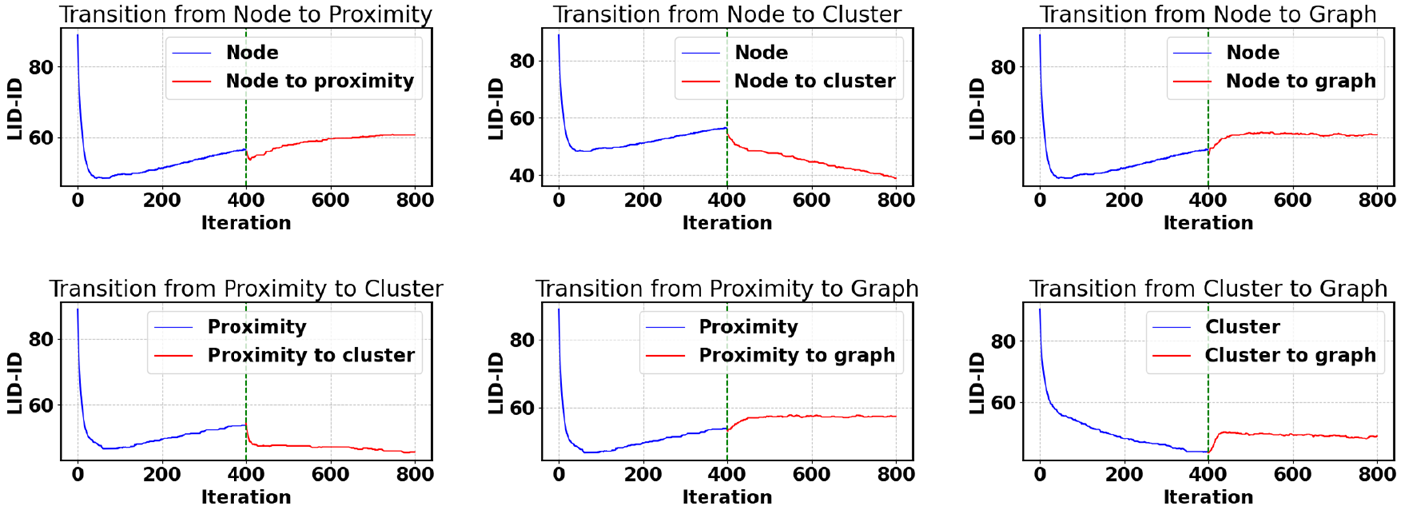}
  
  \caption{Evolution of ({LID--ID}) during training of \textsc{DS-UniGSSL} on the CiteSeer dataset, highlighting geometric distortions introduced by transitions between abstraction levels without filtering.}
  \label{fig:LID_ID_Citeseer_without_filtering}
\end{figure}

In Table \ref{table_2}, we report the performance of \textsc{SS-UniGSSL} and \textsc{DS-UniGSSL} on the same datasets and downstream tasks introduced in the preceding section. For \textsc{DS-UniGSSL}, the evaluation encompasses the twelve possible combinations of abstraction levels. In addition, Figs.~\ref{fig:LID_ID_Cora_without_filtering} and ~\ref{fig:LID_ID_Citeseer_without_filtering} depict the evolution of the gap between the LID and ID (i.e., {LID--ID}) during the training of \textsc{DS-UniGSSL} on the Cora and CiteSeer datasets, respectively, considering six combinations of abstraction levels. Specifically, we conduct a detailed examination of the behavior of {LID--ID} throughout the training process as it transitions between various levels of abstraction. Through this analysis, we identify and highlight several significant trends that emerge during these transitions.

\paragraph{Observation 1} As we can see in Table \ref{table_2}, at least one variant of \textsc{DS-UniGSSL} consistently outperforms \textsc{SS-UniGSSL} across all downstream tasks, highlighting the benefits of combining multiple abstraction levels. We can also observe that no   abstraction-level combination dominates across all downstream tasks and datasets. For instance, \textsc{DS-UniGSSL (node$\rightarrow$cluster)} outperforms the other models in node classification, while \textsc{DS-UniGSSL (node$\rightarrow$proximity)} achieves the best performance in node clustering. Additionally, \textsc{DS-UniGSSL (node$\rightarrow$graph)} surpasses the other models in link prediction. It is also observed that, in most cases, the best-performing variants of {\textsc{DS-UniGSSL}} employ a lower abstraction level in the first stage than in the second stage. For example, the \textsc{DS-UniGSSL} models \textsc{(node$\rightarrow$proximity, node$\rightarrow$cluster}, and \textsc{node$\rightarrow$graph)} achieve the best performance. This key observation suggests that dual-stage learning is more effective when progressing from a lower to a higher level of granularity. Consequently, the set of relevant abstraction level combinations can be narrowed by focusing solely on cases where the first-stage level is lower than the second-stage level.

\paragraph{Observation 2} As shown in Figures \ref{fig:LID_ID_Cora_without_filtering} and \ref{fig:LID_ID_Citeseer_without_filtering}, the gap between the LID and ID undergoes either a discontinuity (e.g., \textsc{node$\rightarrow$cluster} in Figure \ref{fig:LID_ID_Citeseer_without_filtering}) or a sharp change (e.g., \textsc{cluster$\rightarrow$graph} in Figure \ref{fig:LID_ID_Cora_without_filtering}) immediately after the transition between the training stages of \textsc{DS-UniGSSL}. The pronounced shift suggests coarse latent-manifold distortions, likely from cross-level embedding misalignment. This observation suggests that the latent structures experienced a deformation, manifesting as twisting (increase of {LID--ID}) or flattening (decrease of {LID--ID}). This sharp transition indicates substantial latent-representation reconfiguration, which may affect finetuning stability and performance. These results stress the importance of developing new strategies within the pretraining-finetuning pipeline that can alleviate geometric distortions and enable a smoother transition across different abstraction levels in the dual-stage paradigm.

\section{Toward Smooth Transitions}
In this section, we introduce a filtering mechanism designed to mitigate the geometric distortions in dual-stage GSSL identified in the preceding analysis. The purpose of the filtering mechanism is to promote a gradual shift between the pretraining and finetuning phases. In other words, rather than directly switching between level-specific losses, which may introduce geometric distortions in the latent structures, the proposed loss function integrates information from both abstraction levels, thereby facilitating a smoother transition. The filter divides the graph into two disjoint groups of nodes, assigning one to the pretraining loss and the other to the finetuning loss. The proposed dual-stage unified GSSL model incorporating a filtering mechanism is designated as \textsc{DSF-UniGSSL}. We evaluate the performance of \textsc{DSF-UniGSSL} in comparison with \textsc{SS-UniGSSL}, \textsc{DS-UniGSSL}, as well as several state-of-the-art multi-task GSSL methods. {In addition, we conduct a geometric analysis to assess the effect of the filtering mechanism on latent-space geometry during transitions between abstraction levels.} 

\subsection{Multi-Task and Multi-Stage GSSL}

{
\paragraph{Multi-Task GSSL}
Multi-task GSSL jointly optimizes several pretext tasks to learn complementary graph information. AutoSSL~\cite{paper2} selects task combinations using homophily, whereas AutoSGRL~\cite{xie2025autosgrl} searches over augmentations, tasks, and training hyperparameters. AUTAUT~\cite{zhong2026automatic} selects auxiliary tasks for molecular prediction and weights them through gradient alignment. ParetoGNN~\cite{paper1} seeks Pareto-optimal task weights. DyFSS~\cite{zhu2024every} combines task-specific experts using node-specific gates, while GraphTCM~\cite{fang2024exploring} models inter-task correlations. WAS~\cite{fan2024decoupling} separates task selection from weighting through multi-teacher distillation. MGSE~\cite{wen2024coarse} distills multi-granularity prototype students and ensembles their representations. {CurGL~\cite{zeng2025curriculum} uses clustering entropy to guide augmentation and progressively transfer nodes from discrimination to clustering.} These approaches establish the value of complementary supervision. {Our focus is composing selected source--target pairs among four abstraction levels under a unified objective and fixed augmentation pipeline. Gaussian/GMM reference regions in whitened PCA coordinates determine node assignment.} The complete discussion of these methods and their computational characteristics is retained in {{SM Appendix~O}}.

}
\paragraph{Multi-Stage GSSL}
{Multi-stage GSSL organizes pretext tasks into explicit sequential training stages.} GNNs are trained in stages at selected abstraction levels, and the learned representations are used for downstream tasks. The main challenges are twofold: (i) maintaining synergy across stages and (ii) preserving both local and global information when switching abstraction levels. In \cite{paper30}, the model first learns node representations via context prediction and attribute masking. Then, it is fine-tuned to learn graph representations based on a supervised training strategy before performing the downstream task. This process improves downstream performance over multi-task training, but it is label-dependent and limited to graph representation learning (our study focuses on node representation learning). In contrast, \cite{paper33} reports that multi-task training can outperform multi-stage training for node representation learning. {Possible explanations for this gap include misaligned objectives across stages, differences in augmentation policies, and abrupt changes in representation geometry at the stage switch.} \textsc{DSF-UniGSSL} uses a unified contrastive objective and fixed augmentation pipeline across datasets, tasks, and levels. Furthermore, we introduce a pretraining–filtering–finetuning scheme that regulates the hand-off between levels and smooths the geometric transition.

\subsection{Proposed Approach}
\label{filtering_method}
\begin{figure}[h!]
  \centering
  \includegraphics[width=\linewidth]{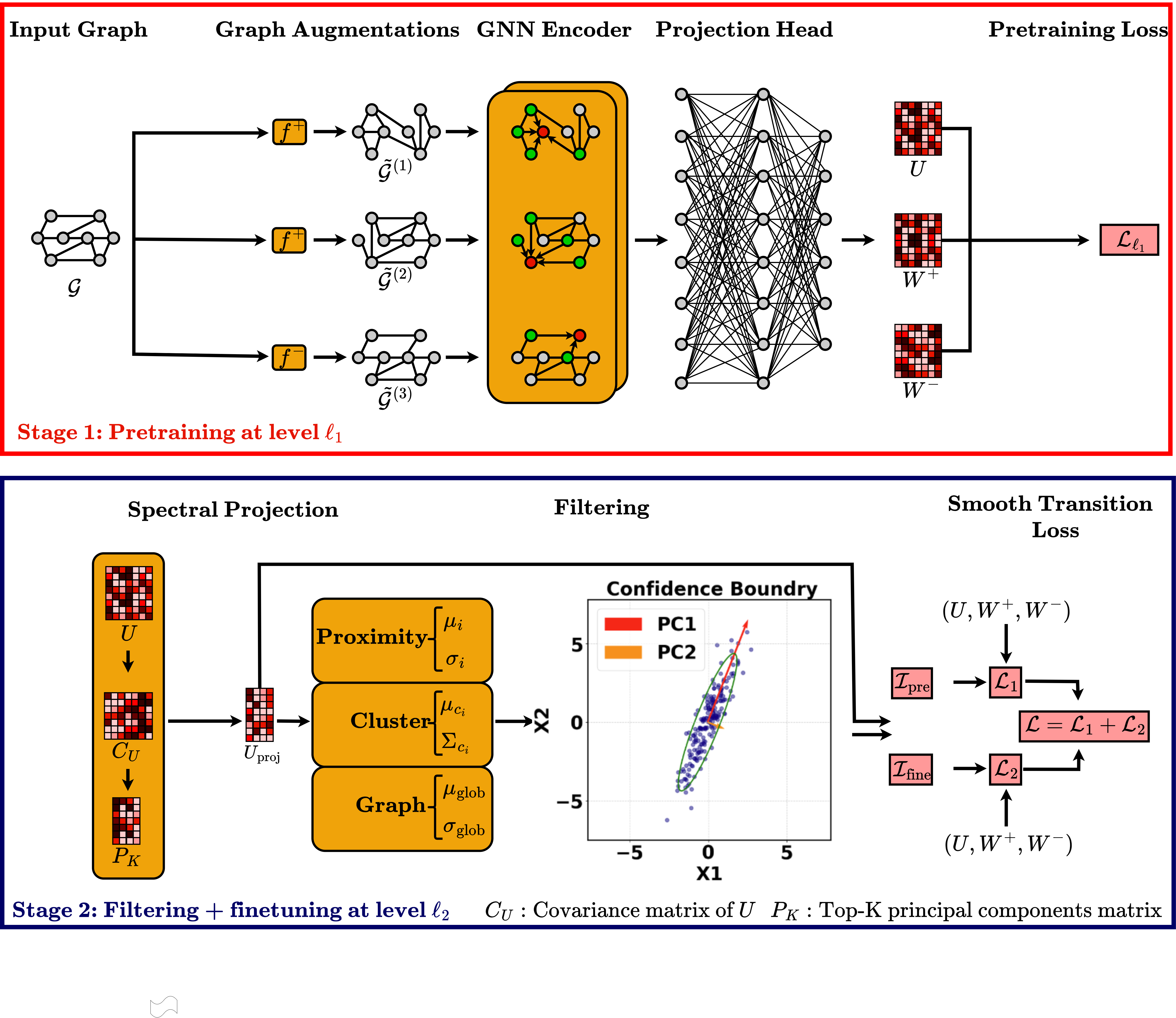}
  \caption{Illustration of the \textsc{DSF-UniGSSL} framework, which operates in two stages. 
  \emph{Stage~1:} a unified contrastive objective is instantiated at level $\ell_1$. Two positive views from uniform edge/feature dropping and one negative view from {node-feature shuffling} are encoded into $U$, $W^{+}$, and $W^{-}$. A critic $\theta(\cdot,\cdot)$ with projection head $k(\cdot)$ contrasts entity embeddings with summaries ${g(\mathcal{H}_{\ell_1}(\cdot))}$ under temperature $\tau$.  \emph{Stage~2:} $U$ is projected by PCA into a low-dimensional spectral space, where node confidence defines the mask $m_i(\delta)$. The mask partitions nodes into $\mathcal{I}_{\text{pre}}$ kept on $\ell_1$ and $\mathcal{I}_{\text{fine}}$ moved to $\ell_2$. The loss is $\mathcal{L} = \mathcal{L}_1 + \mathcal{L}_2$. {The mask is recomputed during training, adapting the allocation of nodes between $\ell_1$ and $\ell_2$.} }
  \label{fig:DSF_UniGSSL}
\end{figure}

After pretraining, we introduce a filtering mechanism to mitigate cross-level geometric distortions and improve downstream performance. The filtering mechanism is based on the principle of dynamically partitioning the graph nodes into two distinct subgroups. Rather than switching directly to the second-stage loss, one subgroup computes the pretraining loss and the other computes the finetuning loss. %
The filter is adapted to the specific characteristics of each abstraction level. %

\paragraph{Spectral projection and whitening}
{For variance-based confidence estimation, canonical-space distances can be misleading because coordinate axes may not reflect the embeddings' variance structure.} To obtain a statistically meaningful distance metric, we project the embeddings \(U \in \mathbb{R}^{N \times J'}\) into a spectral space where the main axes correspond to the principal directions of variation. 
Let \(\mu = \tfrac{1}{N} \sum_{i=1}^{N} U[i]\) denote the global mean of the embeddings, \(P_K \in \mathbb{R}^{J' \times K}\) the matrix of the top \(K\) eigenvectors of the covariance matrix of \(U\), and \(\Lambda_K = \mathrm{diag}(\lambda_1, \ldots, \lambda_K)\) the corresponding eigenvalues. 
The embeddings are then projected and whitened as follows:

\begin{equation}
U_{\text{proj}} = (U - \mu) P_K \Lambda_K^{-1/2} \in \mathbb{R}^{N \times K}.
\end{equation}

{
For the retained components with positive eigenvalues, whitening
gives the projected embeddings identity sample covariance.
Euclidean distance in this space corresponds to Mahalanobis distance
restricted to the retained principal subspace. The transformed embeddings can remain non-Gaussian and lack rotational symmetry.
}

\paragraph{Proximity level}
At this level, filtering relies on the local context estimated through random walks. 
At regular training intervals, each node \(v_i\) initiates a random walk of length \(L\), which defines its neighborhood set \(\mathcal{W}_i\). For every node, we compute the neighborhood centroid in the whitened space as:

\begin{equation}
\mu_i = \frac{1}{|\mathcal{W}_i|} \sum_{j \in \mathcal{W}_i} U_{\text{proj}}[j].
\end{equation}

A node is considered a reliable candidate for the finetuning stage if its embedding remains close to its neighborhood centroid. 
We use a Euclidean radius \(\delta\) to determine inliers, defining the binary mask expressed below:

\begin{equation}
\label{Eq:mask_prox}
m_i = 1 \;\text{if}\; \| U_{\text{proj}}[i] - \mu_i \|_2 \le \delta, \; 0\;\text{otherwise}.
\end{equation}

Nodes satisfying this condition (\(m_i = 1\)) form the set \(\mathcal{I}_{\text{fine}}\) used for the finetuning loss, while the remaining nodes (\(m_i = 0\)) form the set \(\mathcal{I}_{\text{pre}}\) used for the pretraining loss. 
This design ensures that only nodes with embeddings consistent with their local spectral neighborhood contribute to higher-level adaptation, while outliers continue to reinforce stability at the lower level.

\paragraph{Cluster level}
When finetuning is conducted at this abstraction level, filtering operates on the clustered structure of the embeddings. We model the distribution of node embeddings in the whitened spectral space \(U_{\text{proj}}\) using a Gaussian Mixture Model (GMM) with \(C\) components. Let \(\{ \pi_c, \mu_c, \Sigma_c \}_{c=1}^{C}\) denote the parameters of the GMM, where \(\pi_c\), \(\mu_c\), and \(\Sigma_c\) are the mixture weight, mean vector, and diagonal covariance matrix of the \(c\)-th Gaussian component, respectively. The GMM models the data distribution as a weighted sum of Gaussian densities as described in this equation:

\begin{equation}
p(U_{\text{proj}}[i]) = \sum_{c=1}^{C} \pi_c \, \mathcal{N}(U_{\text{proj}}[i]|\mu_c, \Sigma_c).
\end{equation}

{Each node \(v_i\) is assigned to the component with the highest posterior probability,
\[c_i = \arg\max_{1 \leq c \leq C} \, \pi_c \, \mathcal{N}(U_{\text{proj}}[i] \mid \mu_c, \Sigma_c).\]
The marginal density \(p(U_{\text{proj}}[i])\) in Eq.~(11) is common to all components for a given node and cancels in the maximization.} 
We then apply a Mahalanobis distance-based filter to decide whether the node should participate in the finetuning stage:

\begin{equation}
\label{Eq:mask_cluster}
m_i = 1 \;\text{if}\; (U_{\text{proj}}[i] - \mu_{c_i})^\top \Sigma_{c_i}^{-1} (U_{\text{proj}}[i] - \mu_{c_i}) \le \delta^2,\; 0\;\text{otherwise}.
\end{equation}

This criterion defines an ellipsoidal acceptance region around each cluster center, scaled by its covariance. 
The GMM provides a statistically grounded way to adapt filtering to clusters, while the diagonal covariance assumption ensures computational efficiency. Nodes satisfying this condition (\(m_i = 1\)) form the set \(\mathcal{I}_{\text{fine}}\), and the remaining nodes (\(m_i = 0\)) form the set \(\mathcal{I}_{\text{pre}}\), consistent with the proximity-level definition.

\paragraph{Graph level}
{
At the graph level, all nodes share the global embedding mean
\(\mu_{\text{glob}} = \tfrac{1}{N}\sum_{i=1}^{N} U_{\text{proj}}[i]\)
as a reference point. We select nodes within a Euclidean radius
\(\delta\) of this mean.
}

\begin{equation}
\label{Eq:mask_graph}
m_i = 1 \;\text{if}\; \| U_{\text{proj}}[i] - \mu_{\text{glob}} \|_2 \le \delta, \; 0\;\text{otherwise}.
\end{equation}

{
\textit{Refresh schedule.}
During finetuning, PCA is refitted every epoch, starting at epoch~1.
The GMM used for cluster-level filtering is fitted at epoch~1 and
every 20 epochs thereafter for node classification and clustering,
and every epoch for link prediction. The node partition is recomputed
every epoch. GMM refitting is determined solely by these epoch schedules.
}
{
At each GMM fit, we store the mean and diagonal covariance of the
component assigned to each node. Between fits, the filter compares
the current whitened coordinates with these stored values. Refitting
PCA can change the coordinate system, so this reuse is approximate.
For the same current embedding and cached component, let \(s_r\) and
\(s_t\) denote the squared distances in Eq.~(12) under the PCA
transforms from the last GMM fit and the current epoch, respectively.
Both give the same decision if
\(\lvert s_t-s_r\rvert < \lvert s_r-\delta^2\rvert\).
}

As in the previous levels, the nodes satisfying this condition (\(m_i = 1\)) form the set \(\mathcal{I}_{\text{fine}}\) used for the finetuning loss, whereas the remaining nodes (\(m_i = 0\)) form the set \(\mathcal{I}_{\text{pre}}\) used for the pretraining loss.

\paragraph{{Scope and limitations}} {The GMM estimates filtering confidence without imposing a generative prior on the encoder representations. {The reliability of GMM-based confidence estimates depends on how well the fitted components describe the local embedding geometry, particularly for strongly non-elliptical or heavy-tailed distributions.} More broadly, our evaluation focuses on homophilic benchmarks, where proximity and cluster membership motivate the positive targets. Extending these targets and the associated confidence criteria to heterophilous graphs remains a direction for future work.}

\paragraph{{Filtering hyperparameters}}
{The filtering threshold $\delta$ and PCA dimensionality
$K$ are selected separately for each dataset, downstream task, and
source-to-target transition using the grid in {SM Appendix~G}. Selection
uses validation accuracy for node classification and validation ROC-AUC
for link prediction. For node clustering, NMI and ARI are maximized
separately over the grid using the reference labels of all nodes.
Their reported values can therefore correspond to different configurations.
{SM Appendix~P} reports the selected configurations, with NMI-selected pairs
for clustering.}

\paragraph{Finetuning} During the finetuning phase, instead of relying exclusively on a single abstraction level, we employ a joint training strategy that leverages information from both the pretraining and finetuning abstraction levels. The previously defined partition is utilized to divide the nodes into two disjoint subsets: one used for computing the loss at the pretraining abstraction level (\( \mathcal{I}_{\text{pre}} \)), and the other at the finetuning abstraction level (\( \mathcal{I}_{\text{fine}} \)). Given a representation triplet, \( (U, W^+, W^-) \), obtained from three graph augmentations, the loss at the pretraining abstraction level is expressed as:

\begin{equation}
\label{Eq:pre_loss}
    \mathcal{L}_{\text{1}} = \mathcal{L}_{\ell_1}(U[\mathcal{I}_{\text{pre}}], W^+[\mathcal{I}_{\text{pre}}], W^-[\mathcal{I}_{\text{pre}}])\;\text{if}\; |\mathcal{I}_{\text{pre}}| > C, \; 0\;\text{otherwise},  
\end{equation}

\noindent where \(\mathcal{L}_{\ell_1}\) denotes the unified loss function corresponding to the pretraining abstraction level \(\ell_1\). Similarly, the loss at the finetuning abstraction level is:

\begin{equation}
\label{Eq:fine_loss}
    \mathcal{L}_{\text{2}} = \mathcal{L}_{\ell_2}(U[\mathcal{I}_{\text{fine}}], W^+[\mathcal{I}_{\text{fine}}], W^-[\mathcal{I}_{\text{fine}}]) \;\text{if }\; |\mathcal{I}_{\text{fine}}| > C, \; 0\;\text{otherwise},
\end{equation}

\noindent where \(\mathcal{L}_{\ell_2}\) denotes the unified loss function corresponding to the finetuning abstraction level \(\ell_2\). The total loss used for optimization during finetuning is the sum of both components $\mathcal{L} = \mathcal{L}_{\text{1}} + \mathcal{L}_{\text{2}}$.
The filtering formulation facilitates a more gradual transition between different levels of abstraction, allowing the model to progressively adapt from one level to another {with the aim of reducing abrupt changes in learning dynamics.} {Alg. 2} ({{SM Appendix A}}) outlines the learning process of \textsc{DSF-UniGSSL}. {
{{SM Appendix H}} {shows that direct level switching can cause stationary mismatch and gradient shocks, while {\textsc{DSF-UniGSSL}} can mitigate these effects through confidence-based node transfer under local assumptions.} {{SM Appendix I}} reports the complexity, runtime, and memory costs of \textsc{DS-UniGSSL} and \textsc{DSF-UniGSSL}.}

\subsection{Results}

\begin{table*}[h]
\centering

\fontsize{8}{9.6}\selectfont
\setlength{\tabcolsep}{1pt}
\setlength{\tabcolsep}{0.75pt}
\renewcommand{\arraystretch}{0.95}
\caption{Performance and task generalization of the unified GSSL framework with the integration of the filtering mechanism (\textsc{DSF-UniGSSL}). N, P, C, and G denote Node, Proximity, Cluster, and Graph, respectively.} 
\label{table_3}
\begin{tabular}{l|c|c|c|c|c|c|c}
\toprule
 Method & \cora & \citeseer & \pubmed & \dblp & \photo & \comp  & \rank \\ 
\midrule

\multicolumn{8}{c}{\textsc{Node Classification} (Accuracy)} \\ \hline

 \textsc{DSF-UniGSSL (N$\rightarrow$P)} & $ \underline{85.18 \pm \scriptstyle 0.49} $ & $ 72.95 \pm \scriptstyle 0.80 $ & $ \mathbf{85.35 \pm \scriptstyle 0.08} $ & $ \underline{85.18 \pm \scriptstyle 0.18} $ & $ \mathbf{93.21 \pm \scriptstyle 0.19} $ & $ \mathbf{88.35 \pm \scriptstyle 0.87}$ & $\mathbf{2.0}$ \\ 
                                      \textsc{DSF-UniGSSL (N$\rightarrow$C)} & $ \mathbf{85.29 \pm \scriptstyle 0.63} $ & $ 72.98 \pm \scriptstyle 0.81 $ & $ \underline{85.13 \pm \scriptstyle 0.10} $ & $ 84.63 \pm \scriptstyle 0.11 $ & $ 92.73 \pm \scriptstyle 0.33 $ & $ 86.45 \pm \scriptstyle 0.30 $ &  $\underline{2.7}$ \\  
                                      \textsc{DSF-UniGSSL (N$\rightarrow$G)} & $ 85.07 \pm \scriptstyle 0.49 $ & $ 73.05 \pm \scriptstyle 0.87 $ & $ 84.84 \pm \scriptstyle 0.11 $ & $ 84.56 \pm \scriptstyle 0.14 $ & $ \underline{92.77 \pm \scriptstyle 0.32} $ & $ \underline{87.37 \pm \scriptstyle 0.40} $ &  $3.0$ \\  
                                      \textsc{DSF-UniGSSL (P$\rightarrow$C)} & $ 84.66 \pm \scriptstyle 0.23 $ & $ 72.85 \pm \scriptstyle 0.51 $ & $ 83.99 \pm \scriptstyle 0.12 $ & $ \mathbf{85.39 \pm \scriptstyle 0.12} $ & $ 91.57 \pm \scriptstyle 0.44 $ & $ 85.39 \pm \scriptstyle 0.65 $ & $4.5$  \\  
                                      \textsc{DSF-UniGSSL (P$\rightarrow$G)} & $ 84.79 \pm \scriptstyle 0.37 $ & $ \underline{73.55 \pm \scriptstyle 0.86} $ & $ 83.94 \pm \scriptstyle 0.15 $ & $ 84.49 \pm \scriptstyle 0.15 $ & $ 91.82 \pm \scriptstyle 0.19 $ & $ 84.84 \pm \scriptstyle 0.51 $ &  $4.5$ \\  
                                      \textsc{DSF-UniGSSL (C$\rightarrow$G)} & $ 85.14 \pm \scriptstyle 0.68 $ & $ \mathbf{74.05 \pm \scriptstyle 1.06} $ & $ 82.36 \pm \scriptstyle 0.17 $ & $ 83.70 \pm \scriptstyle 0.22 $ & $ 91.92 \pm \scriptstyle 0.18 $ & $ 84.28 \pm \scriptstyle 0.43 $ & $4.3$ \\ \hline 

\multicolumn{8}{c}{\textsc{Node Clustering} (NMI/ARI)} \\ \hline

 \textsc{DSF-UniGSSL (N$\rightarrow$P)} & $ \underline{61.89 / 59.04} $ & $ 44.43 / 45.53 $ & $ \mathbf{38.90 / 34.98} $ & $ \mathbf{53.65 / 56.42} $ & $ \mathbf{62.10 / 44.16} $ & $ \mathbf{54.56/51.88} $ & $\mathbf{1.7}$  \\ 
                                      \textsc{DSF-UniGSSL (N$\rightarrow$C)} & $ 61.32 / 58.04 $ & $ 44.30 / 44.65 $ & $ \underline{38.58 / 34.56} $ & $ 50.95 / 51.57 $ & $ 57.20 / 45.49 $ & $ 53.80 / 52.21 $ & $3.7$  \\  
                                      \textsc{DSF-UniGSSL (N$\rightarrow$G)} & $ 61.20 / 57.33 $ & $ \mathbf{45.40 / 46.43} $ & $ 37.32 / 34.90 $ & $ 52.25 / 53.02 $ & $ \underline{59.01 / 45.56} $ & $ \underline{54.36 / 51.82} $ &  $\underline{2.7}$ \\ 
                                      \textsc{DSF-UniGSSL (P$\rightarrow$C)} & $ 59.70 / 57.38 $ & $ 43.19 / 43.77 $ & $ 34.07 / 32.71 $ & $ \underline{53.39 / 55.01} $ & $ 54.03 / 36.99 $ & $ 51.91 / 49.54 $ & $4.8$  \\  
                                      \textsc{DSF-UniGSSL (P$\rightarrow$G)} & $ 60.63 / 58.27 $ & $ \underline{45.33 / 46.13} $ & $ 34.79 / 33.14 $ & $ 52.02/53.64 $ & $ 52.70 / 34.21 $ & $ 51.84 / 50.89 $ &  $4.2$ \\  
                                      \textsc{DSF-UniGSSL (C$\rightarrow$G)} & $ \mathbf{61.94/58.34} $ & $ 44.60 / 45.54 $ & $ 34.93 / 32.33 $ & $ 47.86 / 52.45 $ & $ 54.60 / 37.86 $ & $ 47.84 / 33.14 $ & $4.0$ \\  \hline 
                                     
\multicolumn{8}{c}{\textsc{Link Prediction} (ROC-AUC)} \\ \hline

 \textsc{DSF-UniGSSL (N$\rightarrow$P)} & $96.44 \pm \scriptstyle 0.03$ & $98.64 \pm \scriptstyle 0.02$ & $ \underline{96.32 \pm \scriptstyle 0.10} $ & $96.16 \pm \scriptstyle 0.03 $ & $95.96 \pm \scriptstyle 0.08$ & $93.38 \pm \scriptstyle 0.17 $ & $3.3$ \\ 
                                      \textsc{DSF-UniGSSL (N$\rightarrow$C)} & $96.81 \pm \scriptstyle 0.16 $ & $ \mathbf{98.90 \pm \scriptstyle 0.03} $ & $\mathbf{96.46 \pm \scriptstyle 0.07}$ & $\underline{96.17 \pm \scriptstyle 0.21} $ & $\underline{96.22 \pm \scriptstyle 0.12}$ & $92.65 \pm \scriptstyle 0.13$ &  $\mathbf{2.3}$ \\  
                                      \textsc{DSF-UniGSSL (N$\rightarrow$G)} & $96.73  \pm \scriptstyle 0.15 $ & $ \underline{98.70\pm \scriptstyle 0.14}$ & $96.27 \pm \scriptstyle 0.02 $ & $ \mathbf{96.24 \pm \scriptstyle 0.14}$ & $\mathbf{96.74 \pm \scriptstyle 0.12}$ & $ 93.27 \pm \scriptstyle 0.08$  & $\underline{2.5}$ \\  
                                      \textsc{DSF-UniGSSL (P$\rightarrow$C)} & $\mathbf{97.00 \pm \scriptstyle 0.05}$ & $ 97.37\pm \scriptstyle 0.08 $ & $95.83 \pm \scriptstyle 0.14$ & $94.85 \pm \scriptstyle 0.20 $ & $ 95.19 \pm \scriptstyle 0.05 $ & $ \mathbf{94.96\pm \scriptstyle 0.25} $ & $3.3$  \\  
                                      \textsc{DSF-UniGSSL (P$\rightarrow$G)} & $\underline{96.89 \pm \scriptstyle 0.19} $ & $ 97.79\pm \scriptstyle 0.08$ & $95.96 \pm \scriptstyle 0.04$ & $ 94.67\pm \scriptstyle0.08 $ & $ 95.14 \pm \scriptstyle 0.12$ & $\underline{94.92 \pm \scriptstyle 0.11}$ &  $3.7$ \\  
                                      \textsc{DSF-UniGSSL (C$\rightarrow$G)} & $ 93.15 \pm \scriptstyle 0.16 $ & $94.88 \pm \scriptstyle 0.06$ & $93.58 \pm \scriptstyle 0.30$ & $ 87.40 \pm \scriptstyle 0.15$ & $ 92.29 \pm \scriptstyle 0.18 $ & $89.58 \pm \scriptstyle 0.14$ & $6.0$ \\ \hline 
                                     
\end{tabular} 

\end{table*}

\begin{table}[h]
\centering

\fontsize{8}{9.6}\selectfont
\setlength{\tabcolsep}{1pt}
\renewcommand{\arraystretch}{0.95}

\caption{Average performance of \textsc{SS-UniGSSL}, \textsc{DS-UniGSSL}, and \textsc{DSF-UniGSSL}. AL denotes the abstraction level, where N, P, C, and G correspond to Node, Proximity, Cluster, and Graph, respectively.}
\label{table_4}
\begin{tabular}{l|l|C{1.3cm}|C{1.3cm}|C{1.3cm}|C{1.3cm}|C{1.3cm}|C{1.3cm}}
\toprule
AL & Method & \cora & \citeseer & \pubmed & \dblp & \photo & \comp \\ 
\midrule
\multicolumn{8}{c}{\textsc{Average Performance}} \\ \hline

\multirow{4}{*}{\textsc{N $\rightarrow$ P}} & \textsc{SS-UniGSSL (N)} & 77.55 & 70.16 & 71.36 & 74.93 & 79.92 & 75.44 \\
                                        & \textsc{SS-UniGSSL (P)} & 77.69 & 69.63 & 70.68 & 71.77 & 80.34 & 77.22 \\  
                                      & \textsc{DS-UniGSSL (N$\rightarrow$P)} & \underline{78.34} & \underline{70.57} & \underline{72.43} & \underline{77.71} & \underline{83.71} & \underline{78.25} \\ 
                                      & \textsc{DSF-UniGSSL (N$\rightarrow$P)} & \textbf{81.17} & \textbf{72.00} & \textbf{73.52} & \textbf{78.33} & \textbf{83.75} & \textbf{78.76} \\ \hline

\multirow{4}{*}{\textsc{N $\rightarrow$ C}} & \textsc{SS-UniGSSL (N)} & 77.55 & 70.16 & \underline{71.36} & 74.93 & 79.92 & 75.44 \\ 
                                    & \textsc{SS-UniGSSL (C)} & 71.88 & 68.36 & 67.82 & 67.24 & 72.43 & 61.42 \\  
                                      & \textsc{DS-UniGSSL (N$\rightarrow$C)} & \underline{80.66} & \underline{71.22} & 71.33 & \textbf{77.79} & \textbf{82.14} & \underline{75.71} \\ 
                                      & \textsc{DSF-UniGSSL (N$\rightarrow$C)} & \textbf{81.14} & \textbf{72.06} & \textbf{73.39} & \underline{77.25} & \underline{82.05} & \textbf{77.63} \\ \hline

\multirow{4}{*}{\textsc{N $\rightarrow$ G}} & \textsc{SS-UniGSSL (N)} & 77.55 & 70.16 & 71.36 & 74.93 & \underline{79.92} & \underline{75.44} \\
                                    & \textsc{SS-UniGSSL (G)} & 73.37 & 69.10 & 70.97 & 72.57 & 73.96 & 70.97 \\  
                                      & \textsc{DS-UniGSSL (N$\rightarrow$G)} & \underline{80.28} & \underline{71.67} & \underline{72.60} & \underline{77.64} & 79.63 & 75.41 \\ 
                                      & \textsc{DSF-UniGSSL (N$\rightarrow$G)} & \textbf{81.00} & \textbf{72.38} & \textbf{72.81} & \textbf{77.69} & \textbf{82.84} & \textbf{78.33} \\ \hline

\multirow{4}{*}{\textsc{P $\rightarrow$ C}} & \textsc{SS-UniGSSL (P)} & 77.69 & \underline{69.63} & \underline{70.68} & 71.77 & \textbf{80.34} & \textbf{77.22} \\
                                    & \textsc{SS-UniGSSL (C)} & 71.88 & 68.36 & 67.82 &  67.24 & 72.43 & 61.42 \\  
                                      & \textsc{DS-UniGSSL (P$\rightarrow$C)} & \underline{78.96} & 69.32 & 70.45 & \underline{76.56} & 79.54 & 75.64 \\ 
                                      & \textsc{DSF-UniGSSL (P$\rightarrow$C)} & \textbf{80.45} & \textbf{71.13} & \textbf{71.29} & \textbf{77.87} & \underline{80.26} & \textbf{77.42} \\ \hline

\multirow{3}{*}{\textsc{P $\rightarrow$ G}} & \textsc{SS-UniGSSL (P)} & 77.69 & 69.63 & 70.68 & 71.77 & \textbf{80.34} & \textbf{77.22} \\

                                    & \textsc{SS-UniGSSL (G)} & 73.37 & 69.10 & 70.97 & 72.57 & 73.96 & 70.97 \\  
                                      & \textsc{DS-UniGSSL (P$\rightarrow$G)} & \underline{79.45} & \underline{70.88} & \textbf{71.61} & \underline{76.13} & 78.47 & 75.79  \\
                                     & \textsc{DSF-UniGSSL (P$\rightarrow$G)} & \textbf{80.77} & \textbf{72.22} & \underline{71.56} & \textbf{77.06} & \underline{79.88} & \underline{77.20} \\  \hline

\multirow{3}{*}{\textsc{C $\rightarrow$ G}} & \textsc{SS-UniGSSL (C)} & 71.88 & 68.36 & 67.82 &  67.24 & 72.43 & 61.42 \\ 

                                    & \textsc{SS-UniGSSL (G)} & 73.37 & \underline{69.10} & \textbf{70.97} & 72.57 & 73.96 & 70.97  \\  
                                      & \textsc{DS-UniGSSL (C$\rightarrow$G)} & \underline{78.89} & 68.89 & 68.98 & \underline{72.61} & \underline{77.29} & \underline{71.22}  \\ 
                                      & \textsc{DSF-UniGSSL (C$\rightarrow$G)} & \textbf{80.07} & \textbf{71.17} & \underline{70.29} & \textbf{72.98} & \textbf{79.60} & \textbf{73.90} \\ \hline

\end{tabular}

\end{table}

\begin{table}[h]
\centering

\fontsize{8}{9.6}\selectfont
\setlength{\tabcolsep}{1pt}
\renewcommand{\arraystretch}{0.95}
\caption{Performance of \textsc{DSF-UniGSSL} and state-of-the-art multi-task learning methods. The three best-performing \textsc{DSF-UniGSSL} variants are included: \textsc{DSF-UniGSSL(N\,$\rightarrow$\,P)}, \textsc{DSF-UniGSSL(N\,$\rightarrow$\,C)}, and \textsc{DSF-UniGSSL(N\,$\rightarrow$\,G)}. N, P, C, and G denote node, Proximity, Cluster, and Graph, respectively. %
}
\label{multi_task}
\begin{tabular}{l|c|c|c|c|c|c}
\toprule
 Method & \cora & \citeseer & \pubmed & \dblp & \photo & \comp \\ 
\midrule
\multicolumn{7}{c}{\textsc{Node Classification (Accuracy)}} \\ \hline

 \textsc{AutoSSL} & $81.75 \pm \scriptstyle 0.25$ & $71.00 \pm \scriptstyle 0.27$ & $78.95 \pm \scriptstyle 0.10$ & $82.89 \pm \scriptstyle 0.14$ & $92.14 \pm \scriptstyle 0.06$ & $83.17 \pm \scriptstyle 0.03$ \\
                                 \textsc{ParetoGNN} & $80.14 \pm \scriptstyle 0.68$ & $62.93 \pm \scriptstyle 1.59$ & $84.58 \pm \scriptstyle 0.21$ & $84.32 \pm \scriptstyle 0.12$ & $92.38 \pm \scriptstyle 0.20$ & $87.16 \pm \scriptstyle 0.11$ \\ 
                                 \textsc{DyFSS}  & $ 83.21\pm \scriptstyle 0.32$ & $72.82 \pm \scriptstyle 0.23$ & $84.77 \pm \scriptstyle0.35 $& $84.13 \pm \scriptstyle0.05 $ & $90.88 \pm \scriptstyle0.08 $ & $79.28 \pm \scriptstyle0.08 $  \\
                                 \textsc{WAS} & $81.76 \pm \scriptstyle 1.17$ & $71.37 \pm \scriptstyle 1.37$ & $79.60 \pm \scriptstyle 0.43$& $83.15 \pm \scriptstyle0.95 $ & $91.72 \pm \scriptstyle0.20 $ & $85.20 \pm \scriptstyle 0.53$  \\
                                 \textsc{GraphTCM}  & $81.68 \pm \scriptstyle 0.25$ & $72.46 \pm \scriptstyle0.10 $ & $77.10 \pm \scriptstyle0.70 $& $83.52 \pm \scriptstyle 0.24$ & $92.06 \pm \scriptstyle 0.19$ & $84.95 \pm \scriptstyle0.34 $  \\
                                 \textsc{MGSE} 
 & $81.09 \pm \scriptstyle 0.58$ 
& $67.61 \pm \scriptstyle 1.26$ 
& $83.02 \pm \scriptstyle 0.28$ 
& $83.50 \pm \scriptstyle 0.58$ 
& $91.61 \pm \scriptstyle 0.19$ 
& $83.70 \pm \scriptstyle 0.36$ \\

\textsc{AUTAUT} 
& $84.70 \pm \scriptstyle 0.40$ 
& $70.11 \pm \scriptstyle 0.96$ 
& $81.92 \pm \scriptstyle 0.40$ 
& $83.95 \pm \scriptstyle 0.19$ 
& $91.87 \pm \scriptstyle 0.44$ 
& $84.04 \pm \scriptstyle 0.74$ \\
                                 \hline

 \textsc{DSF-UniGSSL (N$\rightarrow$G)} & $ 85.07 \pm \scriptstyle 0.49 $ & $ \mathbf{73.05 \pm \scriptstyle 0.87} $ & $ 84.84 \pm \scriptstyle 0.11 $ & $ 84.56 \pm \scriptstyle 0.14 $ & $ \underline{92.77 \pm \scriptstyle 0.32} $ & $ \underline{87.37 \pm \scriptstyle 0.40} $ \\

                                     \textsc{DSF-UniGSSL (N$\rightarrow$C)} & $ \mathbf{85.29 \pm \scriptstyle 0.63} $ & $ \underline{72.98 \pm \scriptstyle 0.81} $ & $ \underline{85.13 \pm \scriptstyle 0.10} $ & $ \underline{84.63 \pm \scriptstyle 0.11} $ & $ 92.73 \pm \scriptstyle 0.33 $ & $ 86.45 \pm \scriptstyle 0.30 $  \\    
                                       \textsc{DSF-UniGSSL (N$\rightarrow$P)} & $ \underline{85.18 \pm \scriptstyle 0.49} $ & $ 72.95 \pm \scriptstyle 0.80 $ & $ \mathbf{85.35 \pm \scriptstyle 0.08} $ & $ \mathbf{85.18 \pm \scriptstyle 0.18} $ & $ \mathbf{93.21 \pm \scriptstyle 0.19} $ & $ \mathbf{88.35 \pm \scriptstyle 0.87}$  \\  \hline
\multicolumn{7}{c}{\textsc{Node Clustering} (NMI/ARI)} \\ \hline

 \textsc{AutoSSL}   &$48.28/37.58$ & $43.75/44.25$& $27.93/25.48$ & $48.23/45.12$&$20.88/12.34$ &$26.62/10.75$ \\ 
                               
                                 \textsc{ParetoGNN}   &$40.15/31.08$ &$14.85/13.25$ &$29.58/35.63$ & $50.32/46.23$& $55.33/44.76$& $51.75/33.99$ \\ 
                                 \textsc{DyFSS}  & $ $54.17/49.19$ $ & $43.60/44.60 $ & $ 33.22/40.56 $& $ 50.67/48.02 $ & $ 57.40/42.14 $ & $ 45.46/32.00 $  \\
                                 \textsc{WAS}  & $52.42/45.99 $ & $ 36.76/37.38 $ & $ 34.31/39.09 $& $50.07/45.85  $ & $ 54.23/40.87 $ & $ 44.25/31.42 $ \\
                                 \textsc{GraphTCM}   & $ 52.15/46.41 $ & $ 43.92/44.45$ & $ 28.20/26.21$& $ 51.12/48.32 $ & $55.35/36.34 $ & $ 46.34/28.82$  \\
                                 \textsc{MGSE} & $50.28/41.18$ & $28.52/26.10$ & $26.66/22.85$ & $44.67/41.11$ & $26.49/18.78$ & $36.45/21.89$ \\ \textsc{AUTAUT} & $58.06/52.86$ & $43.04/44.63$ & $33.22/30.94$ & $50.52/51.57$ & $55.02/38.84$ & $40.72/28.88$ \\
                                 \hline

 \textsc{DSF-UniGSSL (N$\rightarrow$G)} & $ 61.20 / 57.33 $ & $ \mathbf{45.40 / 46.43} $ & $ 37.32 / 34.90 $ & $ \underline{52.25 / 53.02} $ & $ \underline{59.01 / 45.56} $ & $ \underline{54.36 / 51.82} $ \\
                     \textsc{DSF-UniGSSL (N$\rightarrow$C)} & $ \underline{61.32 / 58.04} $ & $ 44.30 / 44.65 $ & $ \underline{38.58 / 34.56} $ & $ 50.95 / 51.57 $ & $ 57.20 / 45.49 $ & $ 53.80 / 52.21 $ \\ 
                     \textsc{DSF-UniGSSL (N$\rightarrow$P)} & $ \mathbf{61.89 / 59.04} $ & $ \underline{44.43 / 45.53} $ & $ \mathbf{38.90 / 34.98} $ & $ \mathbf{53.65 / 56.42} $ & $ \mathbf{62.10 / 44.16} $ & $ \mathbf{54.56/51.88} $ \\ \hline
\multicolumn{7}{c}{\textsc{Link Prediction} (ROC-AUC)} \\ \hline

 \textsc{AutoSSL}  &$85.25 \pm \scriptstyle 0.87$ & $91.25 \pm \scriptstyle 0.67$& $92.21 \pm \scriptstyle 0.18$ &$93.04 \pm \scriptstyle 0.46$ &$94.46 \pm \scriptstyle0.09$ & $91.21 \pm \scriptstyle 0.15
$ \\
                                 \textsc{ParetoGNN}   & $54.89 \pm \scriptstyle 3.32$ & $58.78 \pm \scriptstyle 1.78$&$94.16 \pm \scriptstyle 0.14$ &$93.56 \pm \scriptstyle 0.89$ & $95.04 \pm \scriptstyle 0.05$&$\mathbf{93.51 \pm \scriptstyle 0.03}$ \\ 
                                 \textsc{DyFSS}   & $92.55 \pm \scriptstyle 0.52 $ & $94.10 \pm \scriptstyle0.10 $ & $95.53 \pm \scriptstyle 0.18 $& $95.63 \pm \scriptstyle0.23 $ & $ 94.24\pm \scriptstyle0.07 $ & $92.75 \pm \scriptstyle 0.08 \scriptstyle $  \\
                                 \textsc{WAS}  & $ 92.43\pm \scriptstyle0.07 $ &92.43 $ \pm \scriptstyle0.16 $ & $89.93 \pm \scriptstyle0.13 $& $ 93.78\pm \scriptstyle0.16 $ & $93.86 \pm \scriptstyle0.06 $ & $92.45 \pm \scriptstyle0.19 $ \\
                                 \textsc{GraphTCM}  & $ 90.91\pm \scriptstyle0.37 $ & $94.36 \pm \scriptstyle 0.26 $ & $ 93.55 \pm \scriptstyle 0.48$& $ 95.32\pm \scriptstyle0.16 $ & $93.51 \pm \scriptstyle 0.21$ & $ 92.21\pm \scriptstyle0.20 $ \\
                                 \textsc{MGSE} & $89.25 \pm \scriptstyle 0.17$ & $92.81 \pm \scriptstyle 0.56$ & $95.05 \pm \scriptstyle 0.18$ & $89.18 \pm \scriptstyle 0.45$ & $91.12 \pm \scriptstyle 0.25$ & $91.63 \pm \scriptstyle 0.27$ \\ \textsc{AUTAUT} & $91.33 \pm \scriptstyle 0.65$ & $94.13 \pm \scriptstyle 0.88$ & $94.51 \pm \scriptstyle 0.15$ & $95.42 \pm \scriptstyle 0.28$ & $94.37 \pm \scriptstyle 0.09$ & $92.27 \pm \scriptstyle 0.16$ \\
                                 \hline
 \textsc{DSF-UniGSSL (N$\rightarrow$G)} & $\underline{96.73  \pm \scriptstyle 0.15} $ & $ \underline{98.70\pm \scriptstyle 0.14}$ & $96.27 \pm \scriptstyle 0.02 $ & $ \mathbf{96.24 \pm \scriptstyle 0.14}$ & $\mathbf{96.74 \pm \scriptstyle 0.12}$ & $ \underline{93.27 \pm \scriptstyle 0.08}$ \\

 \textsc{DSF-UniGSSL (N$\rightarrow$C)} & $\mathbf{96.81 \pm \scriptstyle 0.16} $ & $ \mathbf{98.90 \pm \scriptstyle 0.03} $ & $\mathbf{96.46 \pm \scriptstyle 0.07}$ & $\underline{96.17 \pm \scriptstyle 0.21} $ & $\underline{96.22 \pm \scriptstyle 0.12}$ & $92.65 \pm \scriptstyle 0.13$ \\

 \textsc{DSF-UniGSSL (N$\rightarrow$P)} & $96.44 \pm \scriptstyle 0.03$ & $98.64 \pm \scriptstyle 0.02$ & $ \underline{96.32 \pm \scriptstyle 0.10} $ & $96.16 \pm \scriptstyle 0.03 $ & $95.96 \pm \scriptstyle 0.08$ & $93.38 \pm \scriptstyle 0.17 $ \\ \hline
\end{tabular} 

\end{table}

\begin{table}[!t]
\centering
\fontsize{8}{9.6}\selectfont
\renewcommand{\arraystretch}{0.95}
\setlength{\tabcolsep}{1pt}
\caption{Node-classification performance of
\textsc{DSF-UniGSSL} and \textsc{DSF-UniGSSL--w/o-SP}.
\textsc{DSF-UniGSSL--w/o-SP} denotes the variant in which spectral
projection (SP) is removed. AL denotes the abstraction level, where
N, P, C, and G correspond to Node, Proximity, Cluster, and Graph,
respectively.}
\label{table_ablation_spectral}
\begin{tabular}{l|l|c|c|c|c|c|c}
\toprule
AL & Method & \cora & \citeseer & \pubmed & \dblp & \photo & \comp \\
\midrule
\multicolumn{8}{c}{\textsc{Node Classification (Accuracy)}} \\
\hline

\multirow{2}{*}{\textsc{N $\rightarrow$ P}}
& \textsc{DSF-UniGSSL--w/o-SP}
& $84.67 \pm \scriptstyle 0.86$
& $72.12 \pm \scriptstyle 0.78$
& $83.68 \pm \scriptstyle 0.11$
& $84.50 \pm \scriptstyle 0.18$
& $92.52 \pm \scriptstyle 0.09$
& $86.82 \pm \scriptstyle 0.35$ \\
& \textsc{DSF-UniGSSL}
& $85.18 \pm \scriptstyle 0.49$
& $72.95 \pm \scriptstyle 0.80$
& $85.35 \pm \scriptstyle 0.08$
& $85.18 \pm \scriptstyle 0.18$
& $93.21 \pm \scriptstyle 0.19$
& $88.35 \pm \scriptstyle 0.87$ \\
\hline

\multirow{2}{*}{\textsc{N $\rightarrow$ C}}
& \textsc{DSF-UniGSSL--w/o-SP}
& $84.72 \pm \scriptstyle 0.76$
& $71.78 \pm \scriptstyle 0.38$
& $84.44 \pm \scriptstyle 0.14$
& $84.24 \pm \scriptstyle 0.08$
& $92.38 \pm \scriptstyle 0.24$
& $85.75 \pm \scriptstyle 0.38$ \\
& \textsc{DSF-UniGSSL}
& $85.29 \pm \scriptstyle 0.63$
& $72.98 \pm \scriptstyle 0.81$
& $85.13 \pm \scriptstyle 0.10$
& $84.63 \pm \scriptstyle 0.11$
& $92.73 \pm \scriptstyle 0.33$
& $86.45 \pm \scriptstyle 0.30$ \\
\hline

\multirow{2}{*}{\textsc{N $\rightarrow$ G}}
& \textsc{DSF-UniGSSL--w/o-SP}
& $84.24 \pm \scriptstyle 0.53$
& $71.88 \pm \scriptstyle 0.45$
& $83.78 \pm \scriptstyle 0.16$
& $84.41 \pm \scriptstyle 0.13$
& $92.76 \pm \scriptstyle 0.36$
& $86.26 \pm \scriptstyle 0.33$ \\
& \textsc{DSF-UniGSSL}
& $85.07 \pm \scriptstyle 0.49$
& $73.05 \pm \scriptstyle 0.87$
& $84.84 \pm \scriptstyle 0.11$
& $84.56 \pm \scriptstyle 0.14$
& $92.77 \pm \scriptstyle 0.32$
& $87.37 \pm \scriptstyle 0.40$ \\
\hline

\multirow{2}{*}{\textsc{P $\rightarrow$ C}}
& \textsc{DSF-UniGSSL--w/o-SP}
& $84.41 \pm \scriptstyle 0.66$
& $71.45 \pm \scriptstyle 0.59$
& $82.79 \pm \scriptstyle 0.11$
& $84.43 \pm \scriptstyle 0.13$
& $91.31 \pm \scriptstyle 0.41$
& $83.79 \pm \scriptstyle 0.66$ \\
& \textsc{DSF-UniGSSL}
& $84.66 \pm \scriptstyle 0.23$
& $72.85 \pm \scriptstyle 0.51$
& $83.99 \pm \scriptstyle 0.12$
& $85.39 \pm \scriptstyle 0.12$
& $91.57 \pm \scriptstyle 0.44$
& $85.39 \pm \scriptstyle 0.65$ \\
\hline

\multirow{2}{*}{\textsc{P $\rightarrow$ G}}
& \textsc{DSF-UniGSSL--w/o-SP}
& $84.38 \pm \scriptstyle 0.62$
& $72.28 \pm \scriptstyle 0.89$
& $82.25 \pm \scriptstyle 0.19$
& $84.31 \pm \scriptstyle 0.26$
& $91.64 \pm \scriptstyle 0.28$
& $83.83 \pm \scriptstyle 0.50$ \\
& \textsc{DSF-UniGSSL}
& $84.79 \pm \scriptstyle 0.37$
& $73.55 \pm \scriptstyle 0.86$
& $83.94 \pm \scriptstyle 0.15$
& $84.49 \pm \scriptstyle 0.15$
& $91.82 \pm \scriptstyle 0.19$
& $84.84 \pm \scriptstyle 0.51$ \\
\hline

\multirow{2}{*}{\textsc{C $\rightarrow$ G}}
& \textsc{DSF-UniGSSL--w/o-SP}
& $83.08 \pm \scriptstyle 0.75$
& $68.41 \pm \scriptstyle 0.49$
& $73.26 \pm \scriptstyle 0.36$
& $80.51 \pm \scriptstyle 0.17$
& $91.31 \pm \scriptstyle 0.18$
& $83.72 \pm \scriptstyle 0.28$ \\
& \textsc{DSF-UniGSSL}
& $85.14 \pm \scriptstyle 0.68$
& $74.05 \pm \scriptstyle 1.06$
& $82.36 \pm \scriptstyle 0.17$
& $83.70 \pm \scriptstyle 0.22$
& $91.92 \pm \scriptstyle 0.18$
& $84.28 \pm \scriptstyle 0.43$ \\
\bottomrule
\end{tabular}
\end{table}

\begin{figure}[h]
  \centering
  \captionsetup[subfigure]{labelformat=empty}
  
     \includegraphics[width=\linewidth]{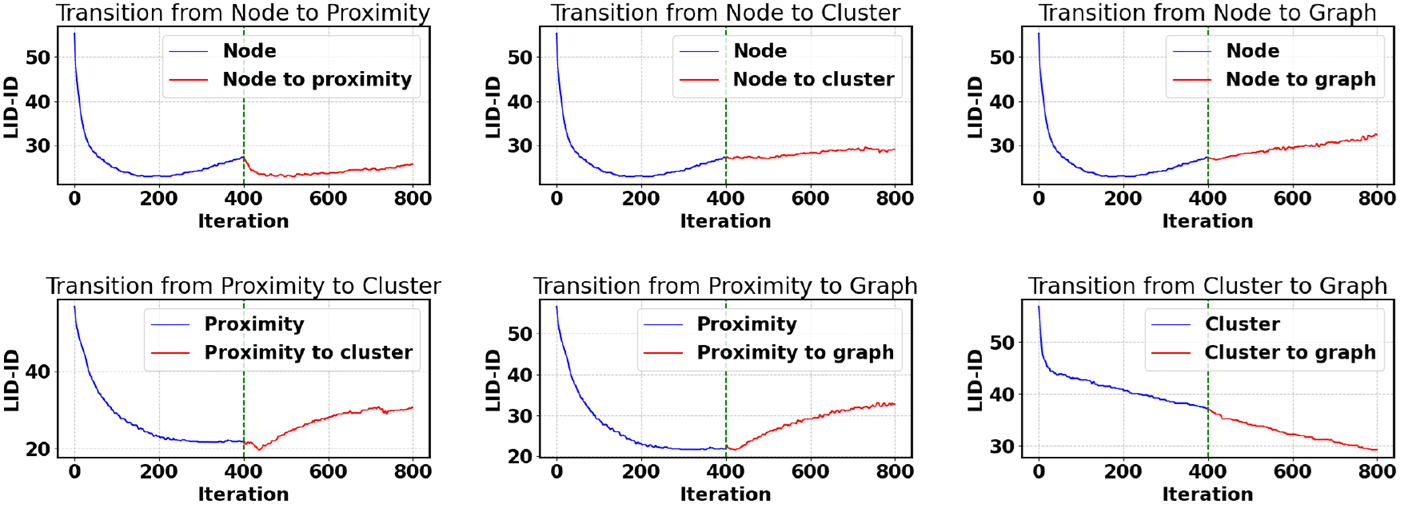}
  
  \caption{Evolution of ({LID--ID}) during the training of \textsc{DSF-UniGSSL} on the Cora dataset, with a filtering mechanism applied in the finetuning phase.}
  \label{fig:LID_ID_Cora_with_filtering}
\end{figure}

\begin{figure}[h]
  \centering
  \captionsetup[subfigure]{labelformat=empty}

     \includegraphics[width=\linewidth]{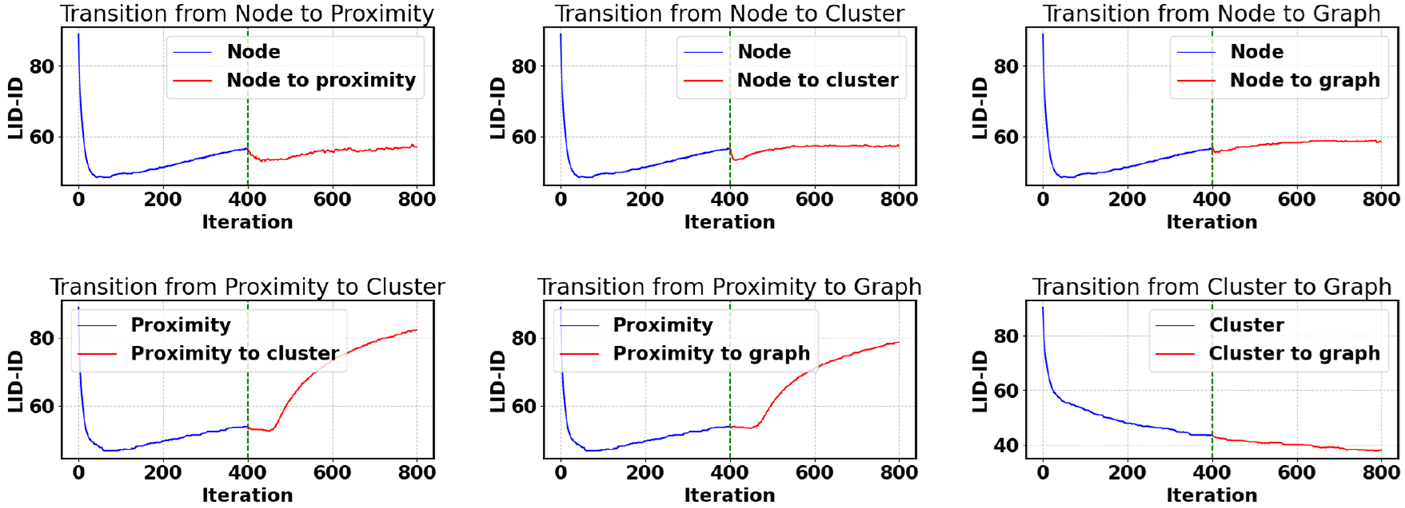}

  \caption{Evolution of ({LID--ID}) during the training of \textsc{DSF-UniGSSL} on the CiteSeer dataset, with a filtering mechanism applied in the finetuning phase.}
  \label{fig:LID_ID_CiteSeer_with_filtering}
\end{figure}

Table \ref{table_3} presents the performance of the proposed dual-stage model with filtering (\textsc{DSF-UniGSSL}), evaluated on the same downstream tasks and datasets employed in prior experiments. Based on the previous findings, we focus on the six low-to-high abstraction transitions. We evaluate the performance of \textsc{DSF-UniGSSL} in comparison to \textsc{SS-UniGSSL} and \textsc{DS-UniGSSL} to assess its relative effectiveness. Table \ref{table_4} shows the average performance of these methods across downstream tasks. Moreover, the top-three performing \textsc{DSF-UniGSSL} models across datasets (i.e., {\textsc{DSF-UniGSSL (N\,$\rightarrow$\,P)}}, {\textsc{DSF-UniGSSL (N\,$\rightarrow$\,C)}}, and {\textsc{DSF-UniGSSL (N\,$\rightarrow$\,G)}}) are compared against state-of-the-art multi-task GSSL methods, and the corresponding results are summarized in Table \ref{multi_task}. Additionally, Figures \ref{fig:LID_ID_Cora_with_filtering} and \ref{fig:LID_ID_CiteSeer_with_filtering} illustrate the evolution of the discrepancy between LID and ID on the Cora and CiteSeer datasets, respectively, throughout \textsc{DSF-UniGSSL}’s training. We analyze the evolution of this discrepancy, with particular emphasis on transitions across abstraction levels. In {{SM Appendix F}
}, we evaluate how dimensionality reduction and nonlinear alternatives to PCA affect the performance of \textsc{DSF-UniGSSL}, while in {{SM Appendix G}}, we evaluate the sensitivity to the filtering threshold and the number of principal components.

\paragraph{Observation 1} As shown in Tables \ref{table_3} and \ref{table_4}, {\textsc{DSF-UniGSSL} achieves higher overall mean performance than
\textsc{SS-UniGSSL} and \textsc{DS-UniGSSL} when averaged across
the evaluated datasets and abstraction-level configurations.} For instance, on the Am. Computers dataset, \textsc{DSF-UniGSSL} achieves on average 77.20\%, compared to 75.33\% for \textsc{DS-UniGSSL} and 71.26\% for \textsc{SS-UniGSSL}. Similarly, on CiteSeer, \textsc{DSF-UniGSSL} reaches 71.82\% on average, outperforming \textsc{DS-UniGSSL} at 70.46\% and \textsc{SS-UniGSSL} at 69.31\%. {The comparison also shows gains over \textsc{DS-UniGSSL} when the pretraining-finetuning abstraction-level pair is held fixed.} For the proximity-to-graph transition, \textsc{DSF-UniGSSL} outperforms
\textsc{DS-UniGSSL} in node classification accuracy (85.13\% vs. 84.35\%),
node clustering scores (50.62\% vs. 49.11\%), and link prediction AUC
(96.15\% vs. 95.06\%). Table~\ref{multi_task} also shows that the three
best-performing \textsc{DSF-UniGSSL} variants outperform the evaluated
state-of-the-art multi-task GSSL methods. These results support the
benefit of filtered dual-stage training across downstream tasks.

{
\paragraph{Observation 2} Table \ref{table_ablation_spectral} reports the performance of \textsc{DSF-UniGSSL} and its counterpart \textsc{DSF-UniGSSL-w/o-SP}, in which the PCA projection is ablated. This ablation compares filtering by node-to-centroid distances in the spectral and original embedding spaces. The gains over the ablated model support spectral projection for filtering across downstream tasks. Due to space constraints, we report only node-classification results. Complete results are provided in {Table~F.3} of {{SM Appendix~F}}.}

\paragraph{Observation 3} Figures  \ref{fig:LID_ID_Cora_with_filtering} and \ref{fig:LID_ID_CiteSeer_with_filtering} depict the evolution of the latent manifold’s geometry during the training of \textsc{DSF-UniGSSL} on the Cora and CiteSeer datasets, respectively. We compare these results with those of the dual-stage model without the filtering mechanism, illustrated in Figures ~\ref{fig:LID_ID_Cora_without_filtering} and ~\ref{fig:LID_ID_Citeseer_without_filtering}, to highlight the impact of the filtering process. {Across the evaluated transitions, the generally smaller LID--ID fluctuations observed with filtering complement the downstream gains and support confidence-based assignment of nodes to the two training objectives.} {{{SM Appendix J}} quantifies transition smoothness and shows that \textsc{DSF-UniGSSL} generally reduces LID--ID fluctuations relative to abrupt cross-level switching.} {
{SM Appendix~L} compares confidence-based partitioning in \textsc{DSF-UniGSSL}
with joint finetuning on all nodes in \textsc{DSJ-UniGSSL} after
source-level pretraining. Reduced LID--ID fluctuations are consistent with the local stability analysis in {SM Appendix~H} and accompany generally stronger downstream performance.
}

\paragraph{Observation 4} {Figures~G.1--G.4} ({{SM Appendix~G}}) report sensitivity to the filtering threshold~\(\delta\) and the PCA dimensionality~\(K\). Performance exhibits broad plateaus across datasets and transitions, with mid‑range settings (e.g., \(\delta\in[4,6]\), \(K\in[32,50]\)) performing reliably ({{SM Appendix~G}} for further details). %

{
\paragraph{Observation 5}
{SM Appendices~M and~N} replace the unified objective in both stages with level-specific losses and single-positive InfoNCE, respectively, while retaining filtering. Across six datasets and six low-to-high transitions, these comparisons support the empirical value of the chosen unified objective and isolate the contribution of its within-view positive term under the retained contrastive construction.
}

\section{Conclusion}
This work presents a graph self-supervised learning framework that exploits multiple levels of graph abstraction to enhance the generalizability of learned representations across diverse downstream tasks. First, we propose a single-level graph self-supervision paradigm using a unified contrastive loss and a fixed data augmentation pipeline across abstraction levels. This unified formulation provides a common ground for comparing level-specific performance and for seamlessly composing different levels within a single pipeline. The second contribution provides a geometric analysis of the dual-stage paradigm to identify distortions that may affect learning dynamics. {The results identify abrupt changes in the LID--ID discrepancy, consistent with substantial reconfiguration of latent structures during the stage transition. This observation motivates preserving useful source-level structure while adapting to the target objective.} To mitigate these effects, we introduce a filtering mechanism aimed at smoothing abrupt geometric distortions that arise during transitional phases. The filter uses distances in the leading PCA subspace to estimate node confidence and guide reassignment from the pretraining to the finetuning objective. {The reported results show generally smoother transition trajectories together with strong overall downstream performance. Comparisons with pretrained joint finetuning and objective replacements further support the contributions of confidence-based filtering and the unified contrastive formulation. The strongest variants also achieve competitive or superior results relative to the evaluated state-of-the-art multi-task GSSL models.} 

{{We use Gaussian approximations to estimate
filtering confidence at the neighborhood, cluster, and graph levels.}
When embeddings are strongly non-elliptical or covariance estimates are
unstable, Mahalanobis distances may give unreliable confidence scores.
Geodesic or graph-based distances offer alternatives worth exploring.
Our experiments focus on homophilic graphs, where proximity helps identify
positive targets. Extending the method to heterophilous graphs would
require adapting proximity, clustering, and filtering
to account for structural roles or node compatibility. These changes
could be combined with signed GNNs or flexible propagation rules.}

\section*{CRediT Author Contributions} \textbf{Mohamed Mahmoud Amar}: Methodology, Software, Writing - Original draft preparation. \textbf{Nairouz Mrabah}: Conceptualization, Methodology, Formal Analysis, Writing - Original draft preparation. \textbf{Mohamed Bouguessa}: Supervision, Validation, Writing - Review, \& Editing. \textbf{Abdoulaye Banire Diallo}: Supervision, Project administration, Funding acquisition.

\section*{Acknowledgments}
The experiments used computing resources provided by the Digital Research Alliance of Canada. N. Mrabah acknowledges a B3 postdoctoral fellowship from the Fonds de recherche du Qu\'ebec (FRQ), Nature et technologies (award~2011136; \href{https://doi.org/10.69777/2011136}{doi:10.69777/2011136}).

\section*{Generative AI Disclosure Statement}
{ChatGPT was used to assist with language editing and manuscript organization during the revision process. No AI-generated experimental results were introduced. No AI-generated or AI-altered images were used. The authors retain responsibility for the final manuscript.}


\small

\begin{thebibliography}{10}
\expandafter\ifx\csname url\endcsname\relax
  \def\url#1{\texttt{#1}}\fi
\expandafter\ifx\csname urlprefix\endcsname\relax\def\urlprefix{URL }\fi
\expandafter\ifx\csname href\endcsname\relax
  \def\href#1#2{#2} \def\path#1{#1}\fi

\bibitem{xie2022self}
Y.~Xie, Z.~Xu, J.~Zhang, Z.~Wang, S.~Ji, Self-supervised learning of graph
  neural networks: A unified review, IEEE transactions on pattern analysis and
  machine intelligence (TPAMI) 45~(2) (2022) 2412--2429.

\bibitem{paper11}
Y.~You, T.~Chen, Y.~Sui, T.~Chen, Z.~Wang, Y.~Shen, Graph contrastive learning
  with augmentations, in: Advances in Neural Information Processing Systems
  (NeurIPS), Vol.~33, 2020, pp. 5812--5823.

\bibitem{bu2024improving}
W.~Bu, X.~Cao, Y.~Zheng, S.~Pan, Improving augmentation consistency for graph
  contrastive learning, Pattern Recognition (PR) 148 (2024) 110182.

\bibitem{lin2023exploratory}
X.~Lin, C.~Zhou, J.~Wu, H.~Yang, H.~Wang, Y.~Cao, B.~Wang, Exploratory
  adversarial attacks on graph neural networks for semi-supervised node
  classification, Pattern Recognition (PR) 133 (2023) 109042.

\bibitem{zhang2023line}
Z.~Zhang, S.~Sun, G.~Ma, C.~Zhong, Line graph contrastive learning for link
  prediction, Pattern Recognition (PR) 140 (2023) 109537.

\bibitem{paper12}
S.~Thakoor, C.~Tallec, M.~G. Azar, M.~Azabou, E.~L. Dyer, R.~Munos,
  P.~Veli{\v{c}}kovi{\'c}, M.~Valko, Large-scale representation learning on
  graphs via bootstrapping, in: International Conference on Learning
  Representations (ICLR), 2022.

\bibitem{paper13}
Y.~Zhu, Y.~Xu, F.~Yu, Q.~Liu, S.~Wu, L.~Wang, Deep graph contrastive
  representation learning, in: International Conference on Machine Learning
  (ICML Workshop on Graph Representation Learning and Beyond), 2020.

\bibitem{paper15}
N.~Lee, J.~Lee, C.~Park, Augmentation-free self-supervised learning on graphs,
  in: Association for the Advancement of Artificial Intelligence (AAAI),
  Vol.~36, 2022, pp. 7372--7380.

\bibitem{paper21}
B.~Perozzi, R.~Al-Rfou, S.~Skiena, Deepwalk: Online learning of social
  representations, in: ACM SIGKDD Conference on Knowledge Discovery and Data
  Mining (KDD), 2014, pp. 701--710.

\bibitem{paper22}
T.~N. Kipf, M.~Welling, Variational graph auto-encoders., in: Advances in
  Neural Information Processing Systems workshop (NeurIPS workshop), 2016, pp.
  1--3.

\bibitem{paper23}
Y.~Liu, W.~Tu, S.~Zhou, X.~Liu, L.~Song, X.~Yang, E.~Zhu, Deep graph clustering
  via dual correlation reduction, in: Association for the Advancement of
  Artificial Intelligence (AAAI), Vol.~36, 2022, pp. 7603--7611.

\bibitem{paper16}
N.~Mrabah, M.~Bouguessa, M.~F. Touati, R.~Ksantini, Rethinking graph
  auto-encoder models for attributed graph clustering, IEEE Transactions on
  Knowledge and Data Engineering (TKDE) 35~(9) (2022) 9037--9053.

\bibitem{paper18}
P.~Velickovic, W.~Fedus, W.~L. Hamilton, P.~Li{\`o}, Y.~Bengio, R.~D. Hjelm,
  Deep graph infomax, in: International Conference on Learning Representations
  (ICLR), 2019.

\bibitem{paper19}
K.~Hassani, A.~H. Khasahmadi, Contrastive multi-view representation learning on
  graphs, in: International Conference on Machine Learning (ICML), 2020, pp.
  4116--4126.

\bibitem{paper25}
A.~v.~d. Oord, Y.~Li, O.~Vinyals, Representation learning with contrastive
  predictive coding, arXiv preprint arXiv:1807.03748 (2018).

\bibitem{paper30}
W.~Hu, B.~Liu, J.~Gomes, M.~Zitnik, P.~Liang, V.~Pande, J.~Leskovec, Strategies
  for pre-training graph neural networks, in: International Conference on
  Learning Representations (ICLR), 2020.

\bibitem{paper1}
M.~Ju, T.~Zhao, Q.~Wen, W.~Yu, N.~Shah, Y.~Ye, C.~Zhang, Multi-task
  self-supervised graph neural networks enable stronger task generalization,
  in: International Conference on Learning Representations (ICLR), 2023.

\bibitem{paper2}
W.~Jin, X.~Liu, X.~Zhao, Y.~Ma, N.~Shah, J.~Tang, Automated self-supervised
  learning for graphs, in: International Conference on Learning Representations
  (ICLR), 2022.

\bibitem{paper4}
E.~Facco, M.~d’Errico, A.~Rodriguez, A.~Laio, Estimating the intrinsic
  dimension of datasets by a minimal neighborhood information, Scientific
  Reports 7~(1) (2017) 1--8.

\bibitem{paper3}
A.~Ansuini, A.~Laio, J.~H. Macke, D.~Zoccolan, Intrinsic dimension of data
  representations in deep neural networks, in: Advances in Neural Information
  Processing Systems (NeurIPS), 2019, pp. 6111--6122.

\bibitem{paper14}
Y.~Zhu, Y.~Xu, F.~Yu, Q.~Liu, S.~Wu, L.~Wang, Graph contrastive learning with
  adaptive augmentation, in: International World Wide Web Conference (WWW),
  2021, pp. 2069--2080.

\bibitem{wang2024generative}
Y.~Wang, X.~Yan, C.~Hu, Q.~Xu, C.~Yang, F.~Fu, W.~Zhang, H.~Wang, B.~Du,
  J.~Jiang, Generative and contrastive paradigms are complementary for graph
  self-supervised learning, in: 2024 IEEE 40th International Conference on Data
  Engineering (ICDE), IEEE, 2024, pp. 3364--3378.

\bibitem{zou2025loha}
Z.~Zou, Y.~Jiang, L.~Shen, J.~Liu, X.~Liu, Loha: Direct graph spectral
  contrastive learning between low-pass and high-pass views, in: Proceedings of
  the AAAI Conference on Artificial Intelligence, Vol.~39, 2025, pp.
  13492--13500.

\bibitem{liang2026clgcl}
J.~Liang, X.~Wei, Z.~Li, {CL-GCL}: Comprehensive and lightweight graph
  contrastive learning, in: Proceedings of the 43rd International Conference on
  Machine Learning (ICML), Vol. 306 of Proceedings of Machine Learning
  Research, PMLR, 2026, pp. 73611--73630.

\bibitem{shen2023neighbor}
X.~Shen, D.~Sun, S.~Pan, X.~Zhou, L.~T. Yang, Neighbor contrastive learning on
  learnable graph augmentation, in: Association for the Advancement of
  Artificial Intelligence (AAAI), Vol.~37, 2023, pp. 9782--9791.

\bibitem{xie2026multi}
Y.~Xie, J.~Jia, C.~Wen, D.~Li, M.~Li, Multi-topology contrastive graph
  representation learning, Science China Information Sciences 69~(2) (2026)
  122102.

\bibitem{paper27}
J.~Li, R.~Wu, W.~Sun, L.~Chen, S.~Tian, L.~Zhu, C.~Meng, Z.~Zheng, W.~Wang,
  What's behind the mask: Understanding masked graph modeling for graph
  autoencoders, in: ACM SIGKDD Conference on Knowledge Discovery and Data
  Mining (KDD), 2023, pp. 1268--1279.

\bibitem{liu2025graph}
Y.~Liu, D.~Bo, W.~Cao, Y.~Fang, Y.~Li, C.~Shi, Graph positional autoencoders as
  self-supervised learners, in: Proceedings of the 31st ACM SIGKDD Conference
  on Knowledge Discovery and Data Mining V. 2, 2025, pp. 1867--1878.

\bibitem{luo2023dual}
Z.~Luo, Y.~Dong, Q.~Zheng, H.~Liu, M.~Luo, Dual-channel graph contrastive
  learning for self-supervised graph-level representation learning, Pattern
  Recognition (PR) 139 (2023) 109448.

\bibitem{paper28}
C.~Wang, S.~Pan, R.~Hu, G.~Long, J.~Jiang, C.~Zhang, Attributed graph
  clustering: A deep attentional embedding approach, in: International Joint
  Conference on Artificial Intelligence (IJCAI), 2019, pp. 3670--3676.

\bibitem{paper17}
N.~Mrabah, M.~Bouguessa, R.~Ksantini, Beyond the evidence lower bound: Dual
  variational graph auto-encoders for node clustering, in: SIAM International
  Conference on Data Mining (SDM), 2023, pp. 100--108.

\bibitem{bhowmick2024dgcluster}
A.~Bhowmick, M.~Kosan, Z.~Huang, A.~Singh, S.~Medya, Dgcluster: A neural
  framework for attributed graph clustering via modularity maximization, in:
  Association for the Advancement of Artificial Intelligence (AAAI), Vol.~38,
  2024, pp. 11069--11077.

\bibitem{chen2024deep}
M.~Chen, B.~Wang, X.~Li, Deep contrastive graph learning with
  clustering-oriented guidance, in: Proceedings of the AAAI Conference on
  Artificial Intelligence, Vol.~38, 2024, pp. 11364--11372.

\bibitem{yang2024local}
K.~Yang, Y.~Liu, Z.~Zhao, P.~Ding, W.~Zhao, Local structure-aware graph
  contrastive representation learning, Neural Networks 172 (2024) 106083.

\bibitem{yan2024empowering}
P.~Yan, K.~Song, Z.~Jiang, Y.~Kang, T.~Lin, C.~Sun, X.~Liu, Empowering
  dual-level graph self-supervised pretraining with motif discovery, in:
  Proceedings of the AAAI Conference on Artificial Intelligence, Vol.~38, 2024,
  pp. 9223--9231.

\bibitem{paper34}
T.~Chen, S.~Kornblith, M.~Norouzi, G.~Hinton, A simple framework for
  contrastive learning of visual representations, in: International Conference
  on Machine Learning (ICML), 2020, pp. 1597--1607.

\bibitem{mccallum2000automating}
A.~K. McCallum, K.~Nigam, J.~Rennie, K.~Seymore, Automating the construction of
  internet portals with machine learning, Information Retrieval 3 (2000)
  127--163.

\bibitem{giles1998citeseer}
C.~L. Giles, K.~D. Bollacker, S.~Lawrence, Citeseer: An automatic citation
  indexing system, in: ACM Conference on Digital Libraries (DL), 1998, pp.
  89--98.

\bibitem{sen2008collective}
P.~Sen, G.~Namata, M.~Bilgic, L.~Getoor, B.~Galligher, T.~Eliassi-Rad,
  Collective classification in network data, AI magazine 29~(3) (2008) 93--93.

\bibitem{tang2008arnetminer}
J.~Tang, J.~Zhang, L.~Yao, J.~Li, L.~Zhang, Z.~Su, Arnetminer: extraction and
  mining of academic social networks, in: ACM SIGKDD Conference on Knowledge
  Discovery and Data Mining (KDD), 2008, pp. 990--998.

\bibitem{shchur2018pitfalls}
O.~Shchur, M.~Mumme, A.~Bojchevski, S.~G{\"u}nnemann, Pitfalls of graph neural
  network evaluation, in: International Conference on Learning Representations
  (ICLR Workshop on the pitfalls of limited data and computation for
  Trustworthy ML), 2023.

\bibitem{paper40}
N.~Mrabah, M.~Bouguessa, R.~Ksantini, A contrastive variational graph
  auto-encoder for node clustering, Pattern Recognition (PR) 149 (2024) 110209.

\bibitem{paper41}
X.~Yang, Y.~Liu, S.~Zhou, S.~Wang, W.~Tu, Q.~Zheng, X.~Liu, L.~Fang, E.~Zhu,
  Cluster-guided contrastive graph clustering network, in: Association for the
  Advancement of Artificial Intelligence (AAAI), Vol.~37, 2023, pp.
  10834--10842.

\bibitem{xie2025autosgrl}
Y.~Xie, Y.~Chang, M.~Li, A.~K. Qin, X.~Zhang, {AutoSGRL}: Automated framework
  construction for self-supervised graph representation learning, Neural
  Networks 194 (2026) 108119.

\bibitem{zhong2026automatic}
Z.~Zhong, D.~Mottin, Automatic auxiliary task selection and adaptive weighting
  boost molecular property prediction, in: Advances in Neural Information
  Processing Systems, Vol.~38, 2025.

\bibitem{zhu2024every}
P.~Zhu, Q.~Wang, Y.~Wang, J.~Li, Q.~Hu, Every node is different: Dynamically
  fusing self-supervised tasks for attributed graph clustering, in: Association
  for the Advancement of Artificial Intelligence (AAAI), Vol.~38, 2024, pp.
  17184--17192.

\bibitem{fang2024exploring}
T.~Fang, W.~Zhou, Y.~Sun, K.~Han, L.~Ma, Y.~Yang, Exploring correlations of
  self-supervised tasks for graphs, in: International Conference on Machine
  Learning (ICML), 2024.

\bibitem{fan2024decoupling}
T.~Fan, L.~Wu, Y.~Huang, H.~Lin, C.~Tan, Z.~Gao, S.~Z. Li, Decoupling weighing
  and selecting for integrating multiple graph pre-training tasks, in:
  International Conference on Learning Representations (ICLR), 2024.

\bibitem{wen2024coarse}
Q.~Wen, M.~Ju, Z.~Ouyang, C.~Zhang, Y.~Ye, From coarse to fine: enable
  comprehensive graph self-supervised learning with multi-granular semantic
  ensemble, in: Forty-first International Conference on Machine Learning
  (ICML), 2024.

\bibitem{zeng2025curriculum}
C.~Zeng, B.~Wang, J.~Yuan, M.~Chen, X.~Li, Multi-task curriculum graph
  contrastive learning with clustering entropy guidance, in: Proceedings of the
  Thirty-Fourth International Joint Conference on Artificial Intelligence,
  2025, pp. 6949--6957.

\bibitem{paper33}
Y.~You, T.~Chen, Z.~Wang, Y.~Shen, When does self-supervision help graph
  convolutional networks?, in: International Conference on Machine Learning
  (ICML), 2020, pp. 10871--10880.

\end{thebibliography}
\end{document}